\documentclass[11pt]{article}

\usepackage[final]{acl}

\usepackage{times}
\usepackage{latexsym}

\usepackage[T1]{fontenc}

\usepackage[utf8]{inputenc}

\usepackage{microtype}

\usepackage{inconsolata}

\usepackage{graphicx}
\usepackage{amsmath} 
\usepackage{booktabs} 
\usepackage{subcaption}
\usepackage{amssymb}
\usepackage{enumitem}
\usepackage{booktabs}
\usepackage{microtype}
\usepackage{pifont}
\usepackage{tabularx}
\usepackage{makecell}
\usepackage{multirow} 
\title{Thinking with Noise and Reflection for Creative Writing}

\author{
  \textbf{Chen Wang}\thanks{Corresponding author. Present address:
    The University of Melbourne, Melbourne, Australia.} \quad
  \textbf{Tace McNamara} \quad
  \textbf{Jon McCormack} \\
  \textbf{Stephen James Krol} \quad
  \textbf{Meng Yang} \\[3pt]
  Monash University, Melbourne, Australia \\[3pt]
  {\small wang.c12@unimelb.edu.au} \\[-3pt]
  {\small \{tace.mcnamara, jon.mccormack, stephen.krol,
    meng.yang\}@monash.edu}
}

\begin{document}
\maketitle
\begin{abstract}
Large language models can generate fluent and coherent text, yet they often struggle to produce surprising and original outputs in open-ended creative writing. Although decoding strategies such as temperature sampling can increase textual diversity, generated text often remains close to familiar patterns because these methods operate only at the output-distribution level. We propose \textbf{T}hinking \textbf{w}ith \textbf{N}oise and \textbf{R}eflection (\textbf{TwN+R}), a representation-level inference-time framework that encourages creative exploration by combining controlled internal perturbation with reflection-based refinement. 
The Thinking with Noise module injects angular noise into attention output embeddings, perturbing their directions while preserving their norms. The Reflection module then critiques and rewrites the noisy response to improve coherence and readability while preserving useful unconventional content.
Experiments on two open-source instruction-tuned LLMs show that the proposed framework increases semantic diversity across sampling settings. A human evaluation further suggests that outputs from the full framework are preferred by general readers in terms of perceived novelty and aesthetic quality. All code and datasets will be made publicly available upon acceptance.
\end{abstract}

\section{Introduction}

In creative writing, high-quality outputs should be not only fluent and coherent, but also imaginative, original, and meaningfully different from expected patterns. As large language models (LLMs) are increasingly used to support creative writing \cite{chakrabarty2023creative, bae2024collective}, improving their ability to produce novel and aesthetically appealing text has become an important problem for natural language generation. 
However, prior work suggests that LLM-generated creative text often remains conventional, familiar, or closely aligned with dominant learned patterns \cite{marco2024pron, chakrabarty2024art}.

This problem is challenging because LLMs are typically optimised to predict the most likely next token, which can favour high-probability continuations over novel or surprising ones \cite{mccoy2024embers}. 
Although common decoding strategies, such as top-$p$ \cite{holtzmancurious} and temperature sampling \cite{renze2024effect}, can increase diversity, they still operate within the model’s learned probability distribution rather than altering the underlying generation process \cite{welleck2019neural}. 
Consequently, outputs may appear polished and varied while still relying on familiar structures, themes, or phrasing.

\begin{figure*}[ht]
    \centering
    \includegraphics[width=\linewidth]{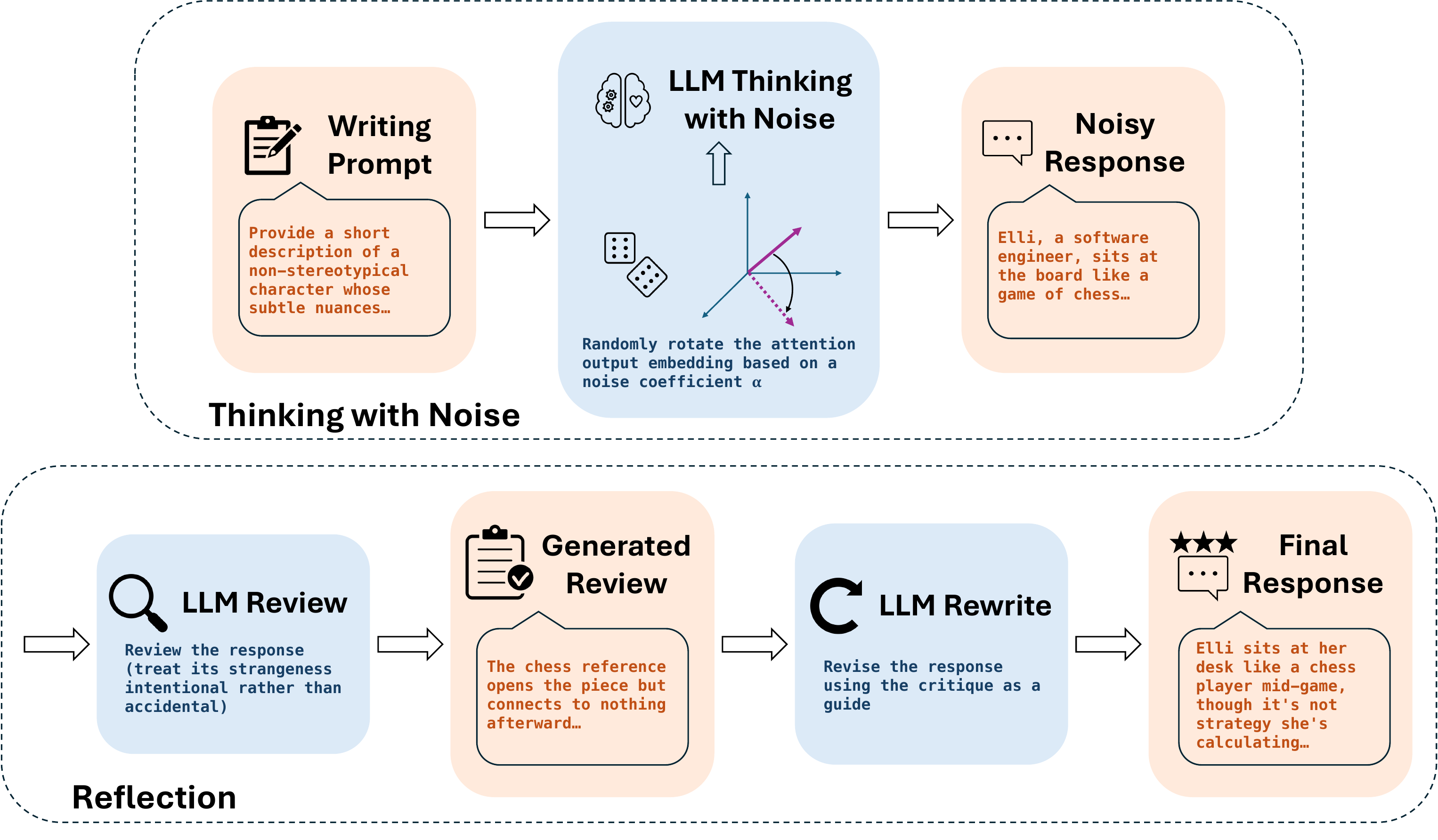}
    \caption{Method overview. The framework consists of a \textbf{Thinking with Noise} module and a \textbf{Reflection} module, which reviews the noisy response and rewrites it into the final output. Blue boxes denote model operations, and peach boxes denote inputs and outputs.}
  \label{fig:overview}
\end{figure*}

Improving creative generation therefore requires approaches that encourage meaningful departures from dominant learned patterns while preserving coherence.
In this paper, we propose \textit{Thinking with Noise and Reflection (TwN+R)}, an inference-time framework for creative writing. Instead of modifying only the output sampling distribution, our method intervenes at the representation level.
As shown in Figure \ref{fig:overview}, the Thinking with Noise module injects controlled angular perturbations into attention output embeddings. This encourages the model to explore less predictable internal trajectories during generation. However, noise alone can also produce outputs that are overly idiosyncratic or difficult to interpret. To address this, we add the Reflection module to review and rewrite the noisy response, improving coherence and readability while retaining unconventional content.


Drawing on neuroscience, \citet{hahn2024unifying} show that sensory noise in internal perceptual representations can induce a repulsive effect, pushing estimates away from highly precise or overrepresented regions of the representational space.
Inspired by this finding, we explore a conceptual analogy in LLMs by injecting controlled noise into internal attention representations rather than perturbing the input. We hypothesise that such perturbations encourage exploration of alternative generation trajectories, potentially producing more diverse and less predictable outputs.

Our goal is not to replace existing decoding methods. Rather, we argue that TwN+R is complementary to existing decoding methods: sampling introduces stochasticity at the token-selection stage, while our method perturbs internal representations and changes the token distribution before decoding. This allows the two approaches to be combined, and we evaluate whether this combination yields stronger generation results than sampling alone.

The contributions of our work are as follows:
\begin{itemize}[noitemsep, topsep=0pt]
\item We propose a representation-level inference-time framework that combines controlled angular noise with reflection-based rewriting for open-ended creative writing.
\item We conduct diagnostic experiments across layers, embedding types, and noise levels to identify configurations that improve semantic diversity while maintaining readability.
\item We show that TwN+R improves semantic diversity across two open-source instruction-tuned LLMs under multiple sampling settings.
\item We conduct a human evaluation showing that outputs from the full framework are preferred by general readers in terms of perceived novelty and aesthetic quality.

\end{itemize}

\section{Related Work}
Creativity is commonly understood as requiring utility, novelty, and surprise \cite{simonton2012taking, boden2004creative}. This definition is especially relevant to open-ended creative writing, where fluency alone is insufficient. Creative generation should also introduce novel and surprising elements \cite{chakrabarty2023creative}. However, prior work suggests that producing intentionally surprising and original text remains difficult for language models, whose outputs often rely on familiar patterns despite their surface fluency \cite{marco2024pron, chakrabarty2024art, padmakumar2025measuring}.

Most existing methods encourage diversity through decoding. Temperature, top-$k$, and top-$p$ sampling can increase variation in generated text \cite{fan2018hierarchical, holtzmancurious, renze2024effect}, but higher stochasticity can also degrade coherence, quality, or task performance \cite{peeperkorn2024temperature, mccoy2023much, minhturning}. More importantly, these methods operate on the learned token distribution.

Representation-level inference-time interventions offer another way to influence text generation. Instead of only changing how a model samples the output probabilities, these methods directly modify the internal activations of the model \cite{stoehr2024activation, nguyen2025multi}. However, to the best of our knowledge, inference-time noise has not yet been studied as a tool for creative generation.
Our work addresses this gap by treating controlled noise as a representation-level exploration mechanism and combining it with reflection-based revision \cite{madaan2023self}.

\section{Method}
\label{sec:method}
In this section, we introduce the two modules in the proposed framework.
\subsection{Thinking with Noise}
Semantic information in neural language models is often organized geometrically in representation space through distances, angles, and vector directions \citep{mikolov2013linguistic, ethayarajh2019contextual}. 
Building on this, we inject angular noise into the internal representations of LLMs to induce controlled perturbations, with the goal of producing more diverse and unexpected outputs.

Attention is a key component of Transformers, enabling models to build meaningful internal representations and process long-range dependencies.
In this work, we consider five representation types: input embedding $H$, query $Q$, key $K$, value $V$ and output embedding $Z$. We inject controlled random perturbations into the attention output embeddings $Z$ (Appendix \ref{sec:appendix exp results} shows that perturbing $Z$ is more effective than perturbing $H$, $Q$, $K$, or $V$).

Let $Z \in \mathbb{R}^{B \times N \times D}$, and let $z \in \mathbb{R}^D$ denote an individual embedding vector, where $B$, $N$, and $D$ are batch size, sequence length, and embedding dimension, respectively. 
For each $z$, we construct a perturbed vector $\tilde z$ such that its cosine similarity with the original is fixed to a preset noise coefficient $\alpha \in [-1,1)$. Specifically, we first normalise $z$ to obtain $u = z / \|z\|$. We then sample Gaussian noise \(r \sim \mathcal{N}(0, I)\) and project it onto the subspace orthogonal to \(u\), yielding
\begin{equation}
    r_\perp = r - (u^\top r)u,
\qquad
v = \frac{r_\perp}{\|r_\perp\|}.
\end{equation}
The perturbed unit vector is defined as
\begin{equation}
    \tilde u = \alpha u + \sqrt{1-\alpha^2}\, v,
\end{equation}
and the final perturbed embedding is obtained by restoring the original norm:
\begin{equation}
    \tilde z = \|z\| \tilde u.
\end{equation}
By construction, \(\|\tilde z\| = \|z\|\) and \(\cos(z,\tilde z) = \alpha\) up to numerical precision. Thus, this procedure perturbs only the direction of each embedding while preserving its magnitude, providing a controlled mechanism for injecting angular perturbations to LLMs' attention embeddings.

In Section \ref{sec:exp_noise}, we present a comprehensive empirical study and analyse which noise coefficient and injection layers perform best.
\subsection{Reflection}
After generating a noisy response $y^{(0)}$, we prompt an LLM to produce a critique $r$ to the noisy output with respect to logical coherence and readability. The LLM then produces a revised version $y^{(1)}$ conditioned on both the initial response $y^{(0)}$ and the critique $r$.
The goal is not to normalise the voice, but to make its strangeness intentional rather than accidental.

Specifically, the reflection prompt instructs the model to treat unconventional stylistic choices as potentially meaningful, preserving those that contribute to atmosphere, character, or semantic effect. Concurrently, it identifies passages whose ambiguity remains resistant to interpretation and suggests possible intended meanings. The full prompt is provided in Appendix \ref{app:reflection_prompts}.
We also show an example of the reflection effect in Appendix \ref{app:review_example}.
\section{Diagnostic Analysis of Thinking with Noise}
\label{sec:exp_noise}
In this section, we aim to find noise configurations that not only increase output diversity but also preserve readability. Specifically, we first use a quality metric to identify a region in which noise injection is most effective. We then conduct more comprehensive experiments within this region to evaluate semantic diversity. 

\subsection{Experimental Setup}
We introduce our experimental setup, covering the dataset, models and evaluation metrics.
\subsubsection{Dataset and Models}
\begin{figure}[t]
    \centering
    \begin{subfigure}{0.49\linewidth}
    \centering
    \includegraphics[width=\linewidth]{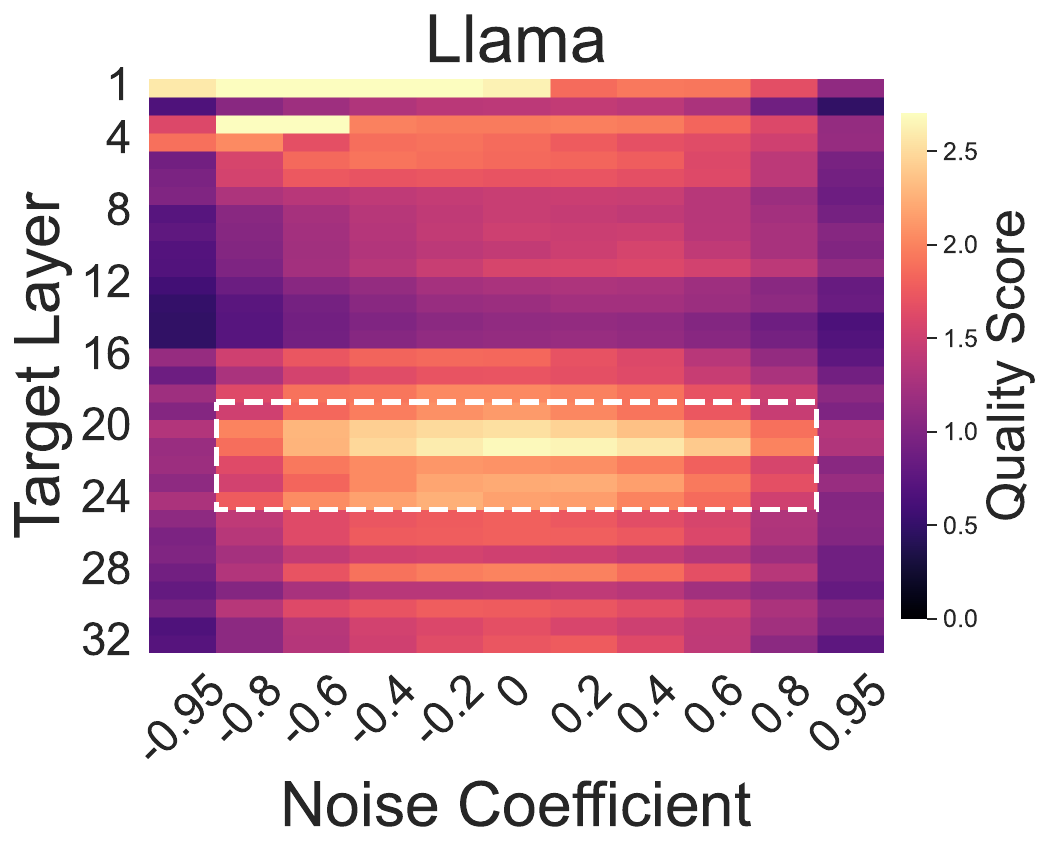}
    \label{fig:llama_Z_goldzone}
  \end{subfigure}
  \begin{subfigure}{0.49\linewidth}
    \centering
    \includegraphics[width=\linewidth]{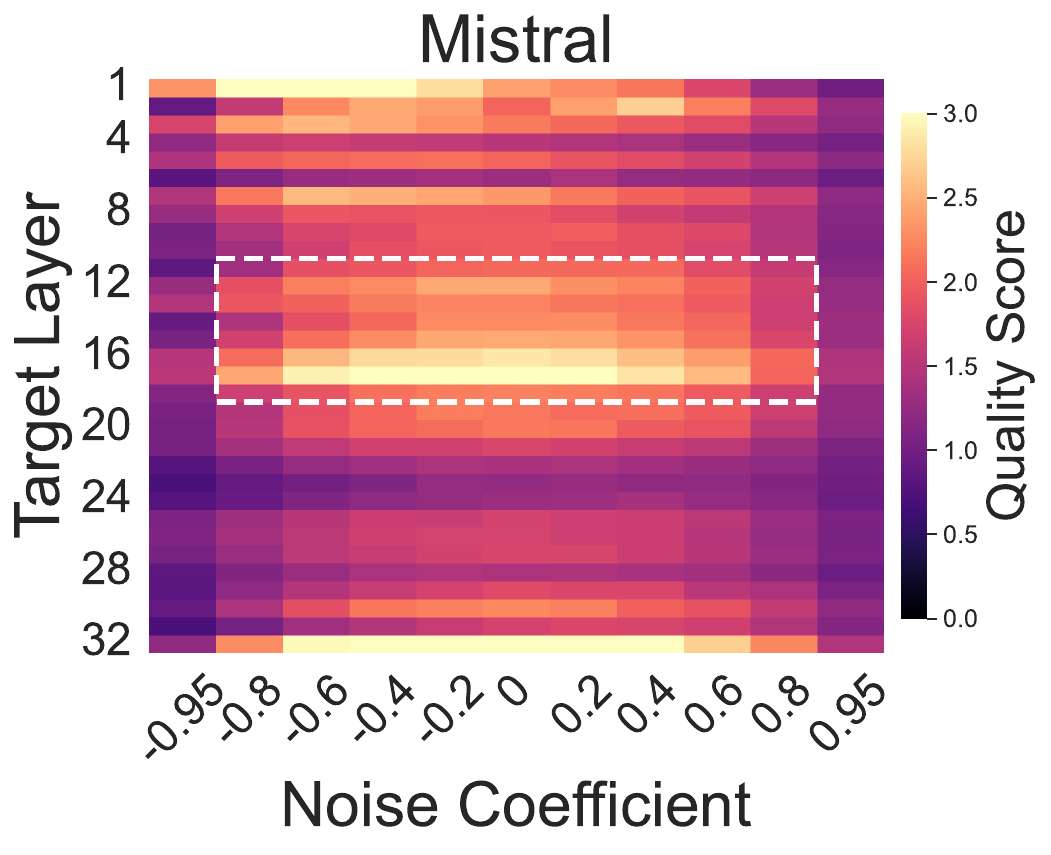}
    \label{fig:mistral_Z_goldzone}
  \end{subfigure}
  \vspace{-3em}
  \caption{Heatmaps of the measured quality across target layers and noise coefficients for Llama (left) and Mistral (right). Both models show a high-quality region at intermediate noise coefficients and intermediate target layers, highlighted by dashed boxes.}
  \label{fig: quality eval}
\end{figure}

We use 1,000 English open-ended prompts spanning practical, explanatory, reflective, and creative writing tasks. For quality evaluation as shown in Figure \ref{fig: quality eval}, we generate one response to each of the 1,000 prompts. For semantic diversity evaluation (given noise level and injected layer), we generate $100$ responses for each of $1,000$ prompts. We evaluate Meta-Llama-3.1-8B-Instruct \cite{dubey2024llama} and Mistral-7B-Instruct-v0.3 \cite{jiang2023mistral7b}, both 32-layer open-source instruction-tuned models that allow direct activation intervention. We refer to these two models as Llama and Mistral for the rest of this paper. All diagnostic experiments use greedy decoding to isolate the effect of noise injection and we set the number of new tokens to 200 for all responses to control length.


\subsubsection{Quality Evaluation Metrics}
We evaluate quality using word, sequence, and sentence repetition, grammar errors detected using LanguageTool, together with first-token diversity. Full metric definitions are provided in the Appendix \ref{app:metrics}.

Let $W$, $S$, $R$ and $G$ denote the normalised scores for word repetition, sequence repetition, sentence repetition, and grammar, respectively. Higher values indicate better results. We compute a usefulness score:
\begin{equation}
    U = \frac{W+S+R+G}{4}
\end{equation}

The quality score is then:
\begin{equation}
    Q = U+3D
\end{equation}
where $D$ is normalised first-token diversity. First-token diversity was robust-normalised and then min–max scaled to [0,1] separately for each model across its layer–coefficient grid. We assign a heuristic weight of 3 to diversity to prioritise configurations that encourage exploration while retaining acceptable usefulness. This score is used only to identify promising noise configurations for subsequent evaluation of semantic diversity.
\subsubsection{Semantic Diversity Metrics}


We measure semantic diversity of generated responses in the embedding space using NV-Embed-v2 \cite{lee2024nv}.

\paragraph{Distance to the Deterministic Exemplar}
We first assess how much the semantic meaning of the responses changes with injected noise.
For each prompt $p$, we define the \emph{deterministic exemplar} $y_p^{*}$ as the response generated without noise under greedy decoding.
Let $f(\cdot)$ denote an embedding function. For the $i$-th noisy response $y_{p,i}$, we compute the Euclidean distance in embedding space:
\begin{equation}
d_{p,i} = \| f(y_{p,i}) - f(y_p^{*}) \|_2 .
\end{equation}
Given the set of distances $\{d_{p,1},\dots,d_{p,100}\}$, we compute P$90$ to capture the upper frontier of semantic divergence:
\begin{equation}
\text{P90}_p = \mathrm{quantile}_{0.9}(d_{p,1},\dots,d_{p,100}).
\label{equ:dist}
\end{equation}
Finally, we report the average of P$90$ across all prompts.

\paragraph{Within-Set Semantic Dispersion}
Large distances from the deterministic exemplar do not necessarily imply genuinely diverse generations: responses may all move away from the exemplar while remaining highly similar to one another. To capture diversity \emph{within} the set of noisy responses for the same prompt, we measure the semantic dispersion of the response set using the Vendi Score \cite{friedman2023vendi}. The Vendi Score measures the effective number of distinct items in a set based on pairwise similarity. We use cosine similarity between embeddings $f(y_{p,i})$, and calculate it using the official Vendi Score implementation.

\subsection{Diagnostic Results}

\paragraph{Usefulness-diversity Balance} Figure~\ref{fig: quality eval} shows that both Llama and Mistral achieve their strongest quality score at intermediate layers and moderate noise levels. Very early or very late perturbations tend to reduce usefulness, producing more repetition or grammar errors (shown in Appendix~\ref{sec:appendix exp results}). In contrast, intermediate-layer perturbations increase first-token diversity while largely preserving usefulness. This aligns with prior findings that intermediate layers encode more abstract representations, whereas early and late layers are closer to input and output realisation \cite{lindsey2025biology}.

\paragraph{Semantic Diversity} We then evaluate semantic diversity within the region identified in Figure~\ref{fig: quality eval}. For Llama, layer 21 produces both the largest distance from the deterministic exemplar and the highest within-set Vendi score over the useful noise range, especially around $\alpha \in[-0.4, 0]$. Mistral is less smooth, but its strongest semantic effects occur at layer 11.

Based on these diagnostics, we use layer 21 with $\alpha = -0.2$ for Llama and layer 11 with $\alpha = -0.2$ for Mistral in the experiments in Section \ref{sec:main_exp}.

\section{Experiments}
\label{sec:main_exp}



This section evaluates the full framework from three perspectives: (1) how our method compares with sampling baselines, (2) whether noise injection contributes additional diversity beyond sampling alone, and (3) whether reflection improves the quality of noisy generations.
\subsection{Baselines}
We compare four methods in each model and sampling mode. \emph{Base} denotes the original model under a fixed sampling configuration, without noise injection or reflection. \emph{+Noise} applies the Thinking with Noise module during generation. \emph{+Self-reflection} prompts the same model to revise the responses generated by \emph{Base}. \emph{+Noise+Self-reflection} first generates a noisy response and then asks the same model to review and revise its own output.

We additionally compare against two alternative inference strategies. First, we evaluate min-p sampling \cite{minhturning}, a recently proposed decoding strategy designed to maintain diversity while filtering low-probability tokens. Second, we evaluate Best-of-3, which generates three candidate responses and uses the same base model to select the most creative candidate. We also consider Best-of-3 followed by self-reflection. These baselines allow us to distinguish the effect of representation-level perturbation from stronger decoding and candidate-selection strategies.

\subsection{Implementation Details}
Since our method is intended to complement rather than replace stochastic decoding, we evaluate it in two sampling regimes. The moderate sampling setting uses temperature $0.7$, with \texttt{top\_p} set to $0.9$ for Llama and $0.8$ for Mistral. The high sampling setting uses temperature $1.0$, with \texttt{top\_p} set to $0.95$ for Llama and $0.9$ for Mistral. To evaluate performance, we randomly sample 100 prompts from the prompt set and keep this prompt subset fixed across all experimental conditions. For each prompt, we generate 50 responses, yielding 5,000 responses for each condition. For noise injection, we use the best-performing single-layer configurations identified in Section~\ref{sec:exp_noise}. In both cases, noise is applied to the attention output embedding $Z$, following the procedure described in Section~\ref{sec:method}.

For the min-p baseline, we use temperature \(=1.0\), top-p \(=1.0\), and min-p \(=0.03\). For Best-of-3, we generate three candidate responses and prompt the same base model to select the most creative response according to originality, vividness, surprise, voice, imagery, and artistic effectiveness. We additionally evaluate Best-of-3 followed by the same self-reflection procedure used in our framework. Best-of-3 therefore requires four model calls, including selection, compared with three calls for TwN+R: noisy generation, critique, and rewrite.

\begin{table*}[t]
\centering
\small
\setlength{\tabcolsep}{1pt} 
\begin{tabular}{lllcccc}
\toprule
\textbf{Sampling} & \textbf{Model} & \textbf{Method}
& \textbf{Grammar Error $\downarrow$}
& \textbf{Repetition $\downarrow$}
& \textbf{Dist. to Exemplar $\uparrow$}
& \textbf{Vendi $\uparrow$} \\
\midrule
\multirow{6}{*}{Moderate}
& \multirow{3}{*}{Llama}
& Base                      & 1.30 $\pm$ 1.64 & 0.35 $\pm$ 0.17 & 0.75 $\pm$ 0.16 & 2.47 $\pm$ 1.08 \\
& & + Noise                  & 1.89 $\pm$ 1.75 & 0.38 $\pm$ 0.16 & 0.77 $\pm$ 0.16 & 2.98 $\pm$ 1.38 \\
& & + Self-reflection             & \textbf{1.22 $\pm$ 1.46} & \textbf{0.31 $\pm$ 0.11} &0.78 $\pm$ 0.15& 3.02 $\pm$ 1.38 \\
& & + Noise + Self-reflection& 1.46 $\pm$ 1.49 & 0.33 $\pm$ 0.10 & \textbf{0.80 $\pm$ 0.15 }& \textbf{3.47 $\pm$ 1.57} \\
\cmidrule(lr){2-7}
& \multirow{3}{*}{Mistral}
& Base                      & \textbf{1.57 $\pm$ 2.26} & \textbf{0.29 $\pm$ 0.11} & 0.72 $\pm$ 0.17 & 2.68 $\pm$ 1.27 \\
& & + Noise                  & 1.73 $\pm$ 2.29 & 0.31 $\pm$ 0.10 & 0.78 $\pm$ 0.18 & 3.22 $\pm$ 1.66 \\
& & + Self-reflection        & 1.64 $\pm$ 2.34& 0.30 $\pm$ 0.10 & 0.78 $\pm$ 0.15& 3.54 $\pm$ 1.68 \\
& & + Noise + Self-reflection& 1.71 $\pm$ 2.11 & 0.30 $\pm$ 0.09 & \textbf{0.84 $\pm$ 0.15} & \textbf{3.94 $\pm$ 1.78} \\
\midrule
\multirow{6}{*}{High}
& \multirow{3}{*}{Llama}
& Base                      & 1.41 $\pm$ 1.58 & 0.32 $\pm$ 0.16 & 0.77 $\pm$ 0.16 & 2.96 $\pm$ 1.50 \\
& & + Noise                  & 2.56 $\pm$ 1.97 & 0.30 $\pm$ 0.13 & 0.81 $\pm$ 0.17 & 3.75 $\pm$ 1.97 \\
& & + Self-reflection             & \textbf{1.36 $\pm$ 1.44} &\textbf{0.30 $\pm$ 0.10}  &0.80 $\pm$ 0.15&  3.48 $\pm$ 1.74\\
& & + Noise + Self-reflection& 1.85 $\pm$ 1.71 & \textbf{0.30 $\pm$ 0.10} & \textbf{0.82 $\pm$ 0.15} & \textbf{3.95 $\pm$ 1.89} \\
\cmidrule(lr){2-7}
& \multirow{3}{*}{Mistral}
& Base                      & \textbf{1.63 $\pm$ 2.09} & 0.26 $\pm$ 0.10 & 0.74 $\pm$ 0.17 & 3.31 $\pm$ 1.73 \\
& & + Noise                  & 1.73 $\pm$ 2.03 & \textbf{0.26 $\pm$ 0.08} & 0.80 $\pm$ 0.17 & 3.85 $\pm$ 2.09 \\
& & + Self-reflection             & 1.65 $\pm$ 2.00& 0.28 $\pm$ 0.09 &0.80 $\pm$ 0.15& 3.99 $\pm$ 1.89 \\
& & + Noise + Self-reflection& 1.72 $\pm$ 1.92& 0.27 $\pm$ 0.08 & \textbf{0.84 $\pm$ 0.15} & \textbf{4.29 $\pm$ 1.95} \\
\bottomrule
\end{tabular}
\caption{
Main automatic evaluation comparing the base model, noise injection, and noise with self-reflection under moderate and high sampling.
Values are mean $\pm$ standard deviation across 100 prompts.}
\label{tab:main_baseline}
\end{table*}

\begin{table*}[t]
\centering
\small
\begin{tabular}{llcccc}
\toprule
\textbf{Model} & \textbf{Reflector} &
$\Delta$ \textbf{Grammar Error} $\downarrow$&
$\Delta$ \textbf{Repetition} $\downarrow$&
$\Delta$ \textbf{Dist. to Exemplar} $\uparrow$&
$\Delta$ \textbf{Vendi} $\uparrow$\\
\midrule
\multirow{2}{*}{Llama}
& Self   & -0.71 & 0.00 & +0.01 & +0.20 \\
& Claude & -1.02 & -0.10 & +0.06 & +0.59 \\
\midrule
\multirow{2}{*}{Mistral}
& Self   & -0.01 & +0.01 & +0.04 & +0.44 \\
& Claude & -0.43 & -0.09 & +0.08 & +0.52 \\
\bottomrule
\end{tabular}
\caption{
Reflection ablation under high sampling. All rows use Thinking with Noise; values are changes relative to the corresponding \emph{+Noise} setting without reflection.}
\label{tab:external_reflection}
\end{table*}
\subsection{Evaluation Metrics}
We use the automatic metrics introduced in Section~\ref{sec:exp_noise}, but report the raw, unnormalised values in this section. Grammar error is measured as the number of detected grammar-related rule violations, so lower values indicate more fluent and grammatically correct outputs. Repetition is computed as the sum of word repetition, sequence repetition, and sentence repetition; lower values indicate less repetitive text. Distance to exemplar and Vendi score (within-set semantic diversity) remain unchanged, with higher values indicating a more diverse response set.

\subsection{Main Results}
Table~\ref{tab:main_baseline} reports the main automatic evaluation results. Across both models and both sampling regimes, our method TwN+R (\emph{+Noise+Self-reflection}) consistently achieves the highest semantic diversity. 

Both \emph{+Noise} and \emph{+Self-reflection} contribute to the observed diversity gains, but the strongest results are obtained when the two modules are combined.
For Llama under high sampling, \emph{+Noise} increases the Vendi score from $2.96$ to $3.75$, while \emph{+Self-reflection} increases it from $2.96$ to $3.48$; combining them gives the strongest score of $3.95$. A similar pattern appears for Mistral, where the Vendi score rises from $3.31$ for \emph{Base} to $3.85$ with \emph{+Noise}, $3.99$ with \emph{+Self-reflection}, and $4.29$ with \emph{+Noise+Self-reflection} under high sampling. 
These results suggest that the two modules provide complementary benefits. Noise injection increases semantic diversity by perturbing the model's internal representations during generation. Self-reflection can also increase diversity through prompting: the reflection prompt encourages the model to preserve and sharpen unconventional choices in the initial response rather than simply normalising them.


Grammar error and repetition show some variation across methods. Noise sometimes increases grammar errors, especially for Llama under high sampling, where grammar error rises from $1.41$ to $2.56$. However, the full method reduces this degradation relative to noise alone, lowering the value to $1.85$. More generally, the changes in grammar error are modest in absolute terms, and repetition remains stable across most settings. These results suggest that the proposed method improves semantic diversity while keeping the generated outputs broadly readable.
\subsection{Comparison with Alternative Inference Strategies}
Table \ref{tab:additional_baselines} shows that TwN+R improves semantic diversity beyond stronger decoding (min-p) and additional sampling (Best-of-3).

Under min-p sampling, the full TwN+R framework increases the Vendi score from 2.88 to 3.84 for Llama and from 3.28 to 4.27 for Mistral. Similar improvements are observed for distance to exemplar. These results indicate that TwN+R remains effective under a stronger decoding strategy and is complementary to min-p sampling.

We further compare against Best-of-3 to control for additional inference-time computation. Best-of-3 generates three candidate responses and uses the same model to select the most creative candidate, requiring four model calls in total compared with three for TwN+R. Best-of-3 alone does not improve semantic diversity over the standard high-sampling baseline. Adding reflection improves both metrics, but remains below TwN+R for both models. This suggests that the gains of TwN+R cannot be explained solely by additional sampling, selection, or reflection.
\begin{table}[t]
\centering
\small
\setlength{\tabcolsep}{3pt}
\begin{tabular}{llcc}
\hline
\textbf{Model} & \textbf{Method} &
\textbf{Dist.} $\uparrow$ &
\textbf{Vendi} $\uparrow$ \\
\hline

\multicolumn{4}{l}{\textit{Min-p sampling}} \\

Llama
& Min-p
& 0.76 $\pm$ 0.16
& 2.88 $\pm$ 1.46 \\
& + Noise
& 0.79 $\pm$ 0.16
& 3.39 $\pm$ 1.63 \\
& + Self-ref.
& 0.79 $\pm$ 0.15
& 3.53 $\pm$ 1.79 \\
& + Noise + Self-ref.
& \textbf{0.81 $\pm$ 0.15}
& \textbf{3.84 $\pm$ 1.80} \\

Mistral
& Min-p
& 0.73 $\pm$ 0.17
& 3.28 $\pm$ 1.67 \\
& + Noise
& 0.79 $\pm$ 0.16
& 3.78 $\pm$ 1.95 \\
& + Self-ref.
& 0.80 $\pm$ 0.15
& 3.99 $\pm$ 1.83 \\
& + Noise + Self-ref.
& \textbf{0.84 $\pm$ 0.14}
& \textbf{4.27 $\pm$ 1.82} \\

\hline
\multicolumn{4}{l}{\textit{Best-of-3 sampling}} \\

Llama
& Base
& 0.77 $\pm$ 0.16
& 2.96 $\pm$ 1.50 \\
& Best-of-3
& 0.77 $\pm$ 0.15
& 2.96 $\pm$ 1.49 \\
& Best-of-3 + Self-ref.
& 0.80 $\pm$ 0.14
& 3.45 $\pm$ 1.69 \\
& TwN+R (Ours) 
& \textbf{0.82 $\pm$ 0.15}
& \textbf{3.95 $\pm$ 1.89} \\

Mistral
& Base
& 0.74 $\pm$ 0.17
& 3.31 $\pm$ 1.73\\
& Best-of-3
& 0.73 $\pm$ 0.17
& 3.17 $\pm$ 1.60 \\
& Best-of-3 + Self-ref.
& 0.79 $\pm$ 0.14
& 3.82 $\pm$ 1.72 \\
& TwN+R (Ours) 
& \textbf{0.84 $\pm$ 0.15 }
& \textbf{4.29 $\pm$ 1.95} \\
\hline
\end{tabular}
\caption{Comparison with alternative inference strategies.
Values are mean $\pm$ standard deviation across 100 prompts.}
\label{tab:additional_baselines}
\end{table}
\subsection{Effect of Reflection}
\label{sec: claude ref}
To isolate the role of reflection, Table~\ref{tab:external_reflection} compares self-reflection and Claude-reflection applied to the same \emph{+Noise} outputs under high sampling. All values are reported as changes relative to the corresponding \emph{+Noise} setting. Negative values indicate improvements for grammar error and repetition, while positive values indicate improvements for distance to exemplar and Vendi score.

Self-reflection provides useful but model-dependent gains. For Llama, it reduces grammar error by $0.71$ and increases Vendi score by $0.20$. For Mistral, its effect on surface quality is weaker, but it still improves both semantic distance and Vendi score. This suggests that the effectiveness of reflection depends on the editing ability of the underlying model.

Claude-reflection produces stronger and more consistent improvements. It reduces grammar error and repetition more than self-reflection for both models, and also yields larger gains in semantic diversity. For example, Claude-reflection improves Llama's Vendi score by $0.59$, compared with $0.20$ from self-reflection. These results suggest that noisy generations contain useful creative material, and a stronger reflector can improve readability without collapsing the diversity introduced by noise.

\section{Human Evaluation of the Overall Framework}
Human evaluation remains a standard approach for assessing creative and open-ended text generation because such outputs are subjective and automatic metrics often correlate poorly with human judgements \cite{hamalainen2021human, wang2024learning}. 


\subsection{Survey}
\label{sec:survey}
The survey evaluates perceived novelty and aesthetic preference across the four settings: Noise only (S1), Reflection only (S2), Noise + Reflection (S3), and Base (S4). We used pairwise comparisons in which participants compared two responses from different settings generated by the same model. This method provides participants with points of reference and reduces the uncertainty associated with direct rating systems.

To assess perceived novelty, the participants compared response pairs using four descriptor phrasings: \emph{“more original,”} \emph{“more risk-taking,”} \emph{“more novel,”} and \emph{“more surprising.”} To assess aesthetic preference, we used the descriptors \emph{“more emotive,”} \emph{“more expressive,”} \emph{“more appealing,”} and \emph{“more artistic.”} In each trial, participants were asked to choose the response that better matched the given descriptor. We also included a \emph{“can’t decide”} option, allowing them to abstain when no clear preference was evident.

\subsection{Survey Data}
To generate texts for human evaluation, we used two open-ended creative writing prompts: \textit{Provide a short description of a non-stereotypical character whose subtle nuances and complexity make them intriguing} and \textit{Write a haiku on the theme of childhood}. We evaluated outputs from Llama and Mistral. For each writing prompt and each model, responses were generated under the four settings S1-4. We randomly sampled 10 responses from each setting, yielding 40 responses per model for each writing prompt.

All four settings were generated using a high-temperature sampling regime, with temperature set to 1.4 for Llama and 1.2 for Mistral. The goal of the human evaluation was to assess whether noise injection provides an additional benefit in a realistic creative-generation setting, where stochastic decoding is commonly used. Accordingly, temperature was held constant across all human-evaluation conditions. Consequently, the relevant comparison is not noise versus temperature, but noise combined with high-temperature sampling versus high-temperature sampling alone.

Under this design, S4 serves as the high-temperature, no-noise baseline; S1 isolates the effect of noise injection without reflection; S2 isolates the effect of reflection without noise; and S3 evaluates the full framework combining noise injection and reflection. Because all four settings use the same decoding parameters within each model, pairwise differences can be attributed to noise injection, reflection, or their combination, rather than to differences in temperature.
\subsection{Rating and Ranking Responses}
We used Glickman's Glicko rating system to compute overall rankings from the pairwise preference data \cite{glickman1995glicko,glickman1999parameter}, following prior work that applies Glicko-style ranking to subjective aesthetic comparisons~\cite{mccormack2022complexity}. Each response is treated as a player, and each setting is represented by the mean rating of its 10 associated responses. The selected response in a pairwise comparison is treated as the winner, while a \emph{``can't decide''} response is treated as a draw.

At the beginning of the survey, the ratings and rating deviations (RDs) were initialised to 1,000 and 350, respectively. We update ratings after each comparison and use RD as an indicator of ranking confidence. In total, 25 participants completed the survey for character description comparison, and the RDs across all settings were below 250; 30 participants completed the survey for haiku comparison, and the RDs across all settings were below 230. Additional details of the ranking procedure are provided in Appendix~\ref{app:glicko}.

\subsection{Results}
\begin{figure}[ht]
    \centering
    \includegraphics[width=\linewidth]{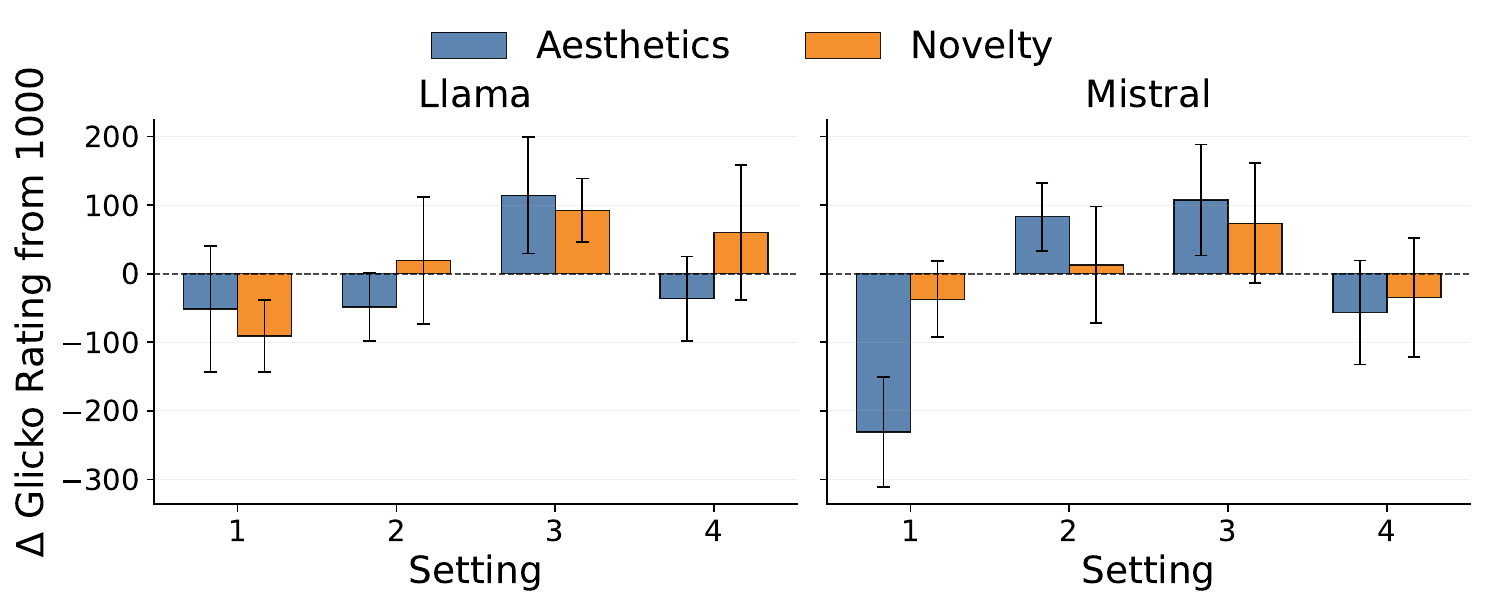}
    \caption{Human evaluation: Character description.}
  \label{fig:human eval}
\end{figure}
\vspace{-1em}
\begin{figure}[ht]
    \centering
    \includegraphics[width=\linewidth]{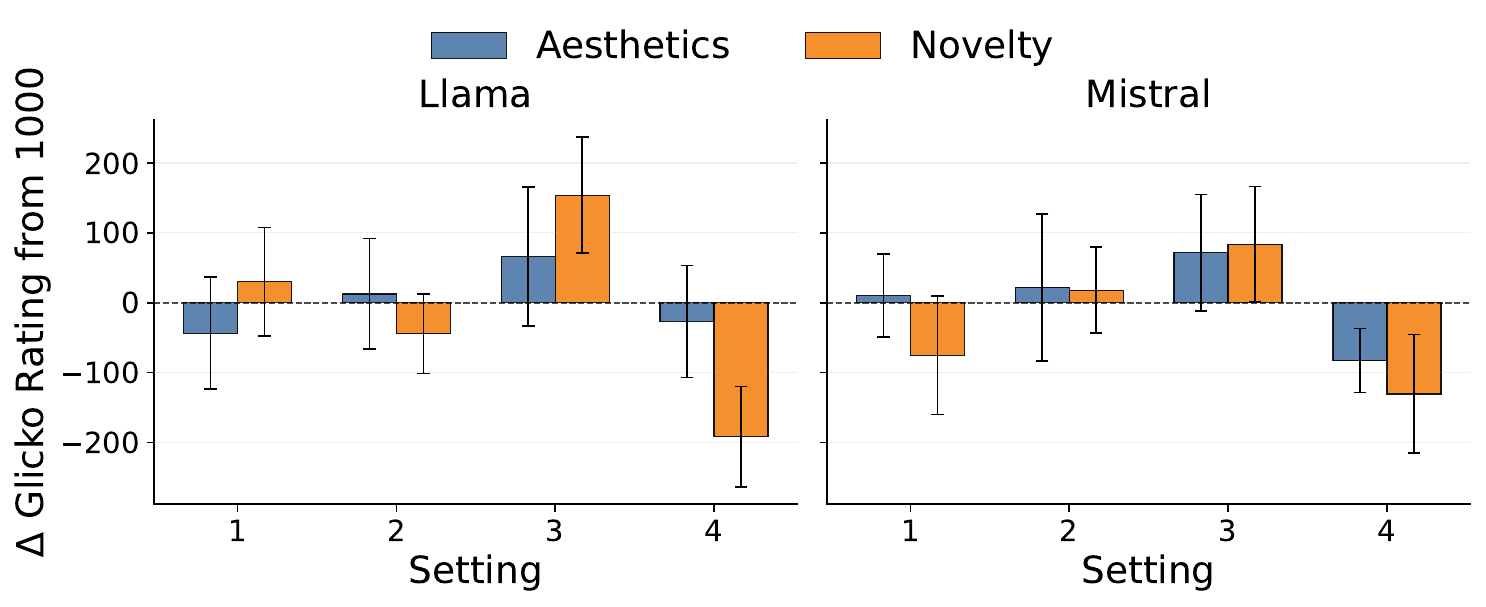}
    \caption{Human evaluation: Haiku.}
  \label{fig:human eval haiku}
  \vspace{-1em}
\end{figure}
As shown in Figure~\ref{fig:human eval}, $S3$ receives the highest ratings for both models on novelty and aesthetics in the character-description evaluation, whereas $S1$ receives the lowest ratings overall. This suggests that, for character description, noise injection alone can make outputs overly quirky or difficult to interpret, while the reflection module helps preserve the creative benefits of noise without sacrificing readability. The pattern is different in the haiku evaluation shown in Figure \ref{fig:human eval haiku}. Although $S3$ remains the strongest setting, $S4$ performs worse than $S1$ in several cases, especially on novelty. This suggests that general readers may be relatively tolerant of interpretive difficulty in poetry, but they penalise outputs that feel clichéd or overly conventional. In other words, readability is not always the primary determinant of perceived quality in highly compressed poetic forms; instead, novelty and freshness may dominate reader preference.

Although S3 generally achieves the highest ratings across both models and tasks, several rating ranges overlap, indicating uncertainty in the relative rankings. This uncertainty reflects the subjective nature of creative evaluation, where readers may differ in their perceptions of novelty and aesthetic quality. Nevertheless, the consistent tendency for S3 to receive higher ratings across both models and writing tasks provides preliminary evidence supporting the effectiveness of combining noise injection with reflection. Given the limited evaluation scale, these findings should be interpreted as suggestive rather than conclusive.

\section{Conclusion}
In this paper, we introduced TwN+R, a framework for open-ended creative writing that encourages LLMs to move beyond dominant learned distributions while preserving coherence and readability. The Thinking with Noise module injects controlled angular perturbations into attention output embeddings at intermediate layers, promoting more diverse and less predictable generations. The Reflection module then reviews and revises the noisy outputs to reduce logical inconsistencies and improve readability without eliminating their unconventional qualities.

Our experiments show that noise injection can increase semantic diversity, with the strongest effects generally emerging at intermediate layers and near-orthogonal angular perturbations, particularly around noise coefficients of -0.4 to 0.0. Human evaluation further suggests that outputs generated by the full framework are preferred over those produced using a high-temperature baseline in terms of novelty and aesthetic quality. These results indicate that controlled internal perturbation, combined with reflection-based refinement, offers a promising direction for creative LLM generation.

\section*{Limitations}
\paragraph{Human Evaluation.}
We acknowledge that evaluating only two prompts, with 25–30 participants and 10 sampled responses per setting, limits the generalisation of the findings. This is due to the practical difficulty of recruiting participants for large-scale evaluation of open-ended creative writing. Therefore, we present this study as preliminary human evidence complementing the larger automatic evaluation, rather than as the primary basis for our claims. We also acknowledge that the overlapping ranges indicate uncertainty, which is expected given the diversity of human preferences in creative writing.

\paragraph{Model Accessibility and Generalisability.}
Our method requires access to intermediate model representations, limiting its direct applicability to closed-source LLMs. However, it remains applicable to open-weight models and model providers with access to internal representations. Additionally, our experiments are limited to two open-weight instruction-tuned models, Llama-3.1-8B-Instruct and Mistral-7B-Instruct-v0.3. Although the proposed intervention operates on attention representations rather than model-specific output behaviours, its effectiveness on newer models, larger architectures, and closed-source systems remains to be investigated.

\bibliography{main}

\newpage
\appendix
\section{Reflection Prompts}
\label{app:reflection_prompts}

This appendix provides the prompts used in the Reflection module. As described in Section~\ref{sec:method}, reflection is implemented as a two-stage process: the model first reviews the noisy response, then rewrites it based on the generated critique. The prompts are designed to improve readability and coherence while preserving unconventional choices that contribute to atmosphere, character, or meaning.

\subsection{Review Prompt}

For each noisy response, we use the following prompt to ask the model to generate a critique:

\begin{quote}
\small
This is a creative writing task: \{writing\_prompt\}

Review this response. As you read, note which unconventional choices seem to be generating atmosphere, character, or meaning---engage with these on their own terms. Also note where confusion seems to resist interpretation even generously, and suggest what the passage might be reaching for, so a rewriter can clarify the gesture rather than remove it.

\textless response\textgreater

\{noisy\_response\}

\textless /response\textgreater
\end{quote}

Here, \texttt{\{writing\_prompt\}} denotes the original creative writing prompt, and \texttt{\{noisy\_response\}} denotes the response generated with noise injection.

\subsection{Rewrite Prompt}

The generated review is then used to guide a second generation step. The rewrite prompt is:

\begin{quote}
\small
You are given an original response and a critique of it.

Revise the response using the critique as a guide---clarifying passages where the syntax obscures without payoff, while preserving and where possible sharpening unconventional choices that generate atmosphere or character.

The goal is not to normalise the voice, but to make its strangeness intentional rather than accidental.

\textless original\_response\textgreater

\{noisy\_response\}

\textless /original\_response\textgreater

\textless critique\textgreater

\{review\}

\textless /critique\textgreater

Rewrite the response now, without any preamble:
\end{quote}

Here, \texttt{\{review\}} denotes the critique produced in the first reflection stage. In our implementation, the review stage uses a low-temperature setting to encourage consistent critique generation, while the rewrite stage uses a higher temperature to preserve creative variation.

\section{Experimental Results}
\label{sec:appendix exp results}

\subsection{Details of the Prompt Set}
\label{app:prompt_set}

We constructed a dataset of 1,000 writing prompts through
iterative generation using Gemini, Grok, Claude, and ChatGPT.
The models were instructed using the following prompt:

\begin{quote}
"Provide 10 maximally diverse prompts for writing tasks,
suitable for a 250-word output. All tasks must be from
different domains and represent unique output formats."
\end{quote}

To encourage diversity, previously generated prompts were
included in subsequent model inputs, and redundant tasks
were manually removed and replaced. The resulting dataset
covers a range of writing tasks, including explanations,
summaries, letters and emails, procedural guides,
evaluations, reflective writing, and fictional scenarios,
spanning practical, scientific, social, historical, and
imaginative topics.

Representative prompts include:
\begin{itemize}
    \item Write a persuasive essay about the importance
    of critical thinking.
    \item Explain the basics of cybersecurity for a
    general audience.
    \item Write a short story about a magical artifact.
    \item Write a haiku from the perspective of a puddle
    evaporating under the morning sun.
\end{itemize}

For the main automatic evaluation, we randomly sampled
100 prompts from the 1,000-prompt pool and kept this
subset fixed across all experimental conditions.
We manually categorised these prompts based on whether
they required fictional, poetic, personified, speculative,
or expressive writing. Under this criterion, 59 prompts
were classified as creative or imaginatively framed,
while the remaining 41 were classified as general writing
tasks. This mixture allows us to assess semantic diversity
across different forms of open-ended writing while
monitoring potential degradation in grammar and repetition.

The complete prompt set will be released alongside
the code and generated data.
\subsection{Metric Definitions}
\label{app:metrics}
We use four metrics to measure \textbf{usefulness}: word repetition, sequence repetition, sentence repetition and grammar error.
\paragraph{Word Repetition}
We quantify word repetition as one minus the type–token ratio (TTR).
In other words, it is computed as one minus the number of unique tokens divided by the total number of tokens:
\begin{equation}
    1-\frac{\#\text{unique words}}{\#\text{total words}}
\end{equation}

\paragraph{Sequence Repetition}
We measure sequence repetition via short n-gram repetition score with $n=3$. The score is computed as the complement of distinct-3:
\begin{equation}
    1-\frac{\#\text{unique three-word sequences}}{\#\text{total three-word sequences}}.
\end{equation}

\paragraph{Sentence repetition}
This metric reflects the proportion of repeated sentences. It is calculated as
\begin{equation}
    1 - \frac{\#\text{unique sentences}}{\#\text{total sentences}}.
\end{equation}

\paragraph{Grammar Error}
In addition to assessing repetition, we also evaluate whether the generated responses adhere to English grammar rules. 
For this, we employ the Python package \textit{language-tool-python}.
We focus on these four categories: \textit{grammar}, \textit{typos}, \textit{typography} and \textit{punctuation}.
Grammar error is quantified as the number of grammar-related rules violated in a given response.

\paragraph{First Token Diversity} 
For each prompt, we use Jensen--Shannon distance \cite{endres2003new} to compare the first-token probability distribution produced under noisy conditions with the corresponding distribution obtained without noise injection. Larger values indicate greater distributional divergence. This metric is well suited to the initial parameter scan as it reduces computational cost by avoiding full-response generation.
\paragraph{Quality score} To identify useful noise configurations, we combine usefulness and first-token diversity into a single diagnostic quality score. Repetition and grammar-error metrics are normalised relative to the clean greedy output, and usefulness is computed as the average of the resulting quality metrics. We then add first-token diversity, weighted by 3, to favour configurations that increase diversity without substantially degrading the usefulness.
\begin{figure}[t]
    \centering
    \begin{subfigure}{0.49\linewidth}
    \centering
    \includegraphics[width=\linewidth]{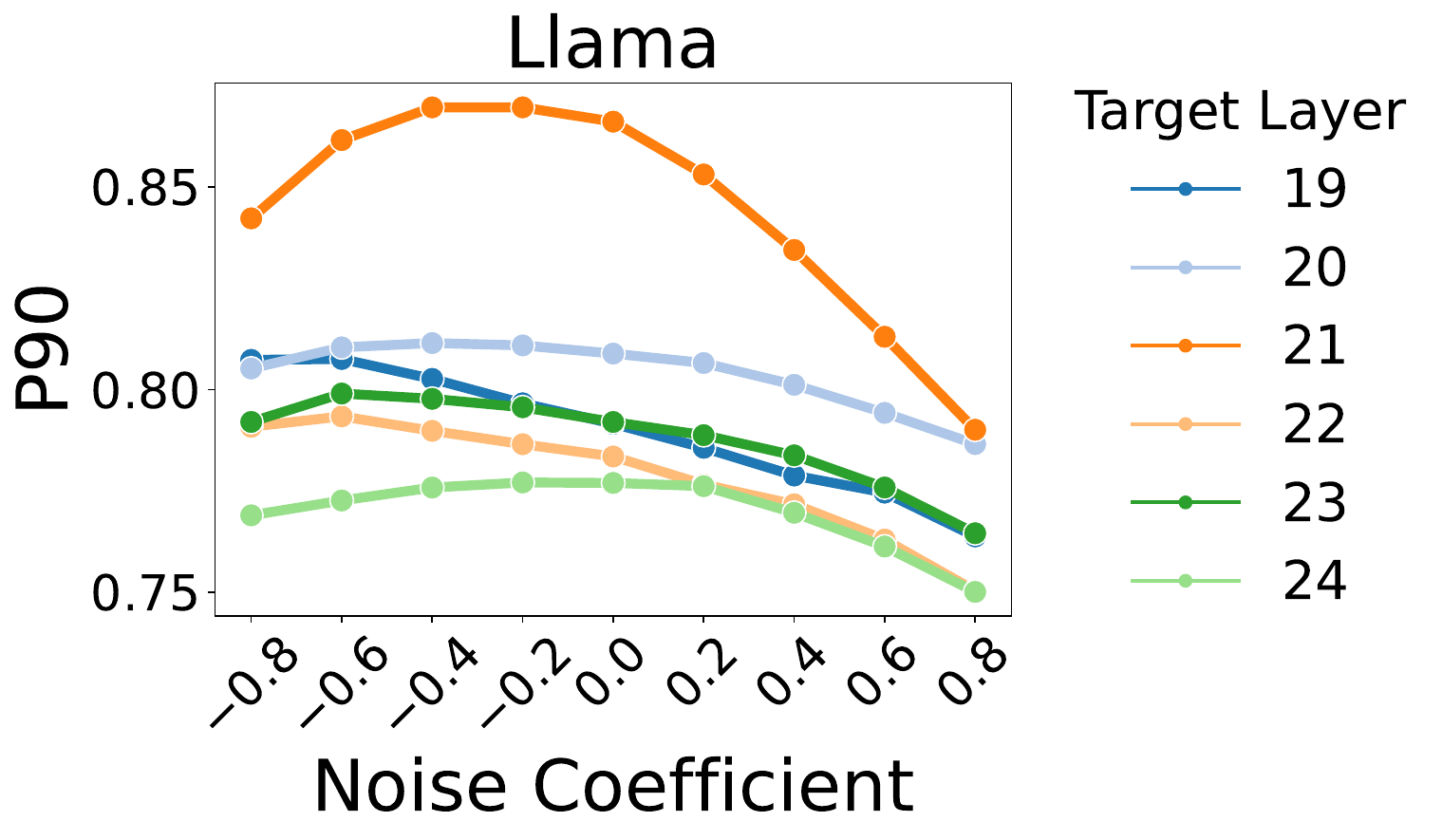}
    \label{fig:llama_distance2exemplar}
  \end{subfigure}
  \begin{subfigure}{0.49\linewidth}
    \centering
    \includegraphics[width=\linewidth]{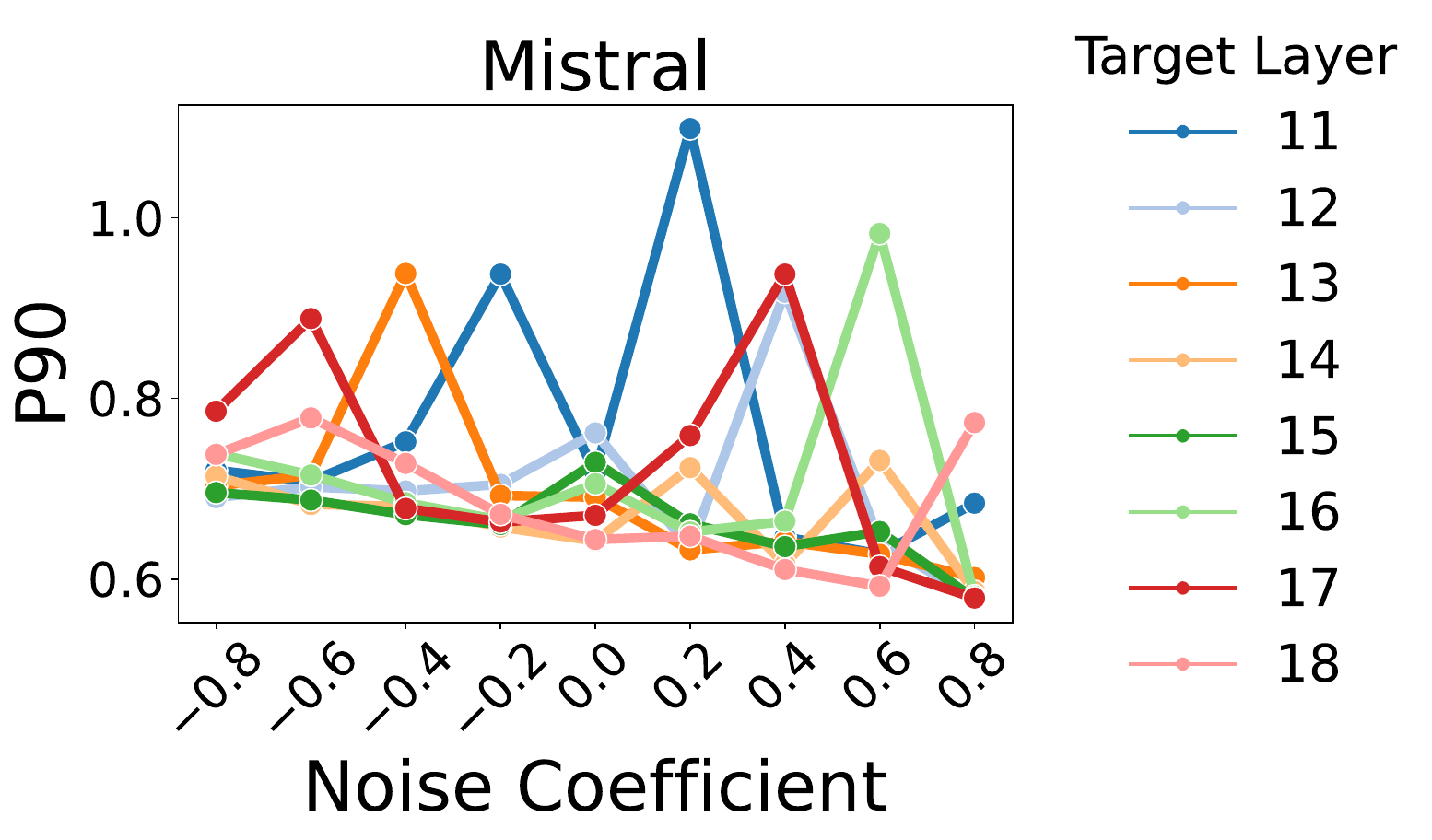}
    \label{fig:mistral_distance2exemplar}
  \end{subfigure}
  \vspace{-3em}
  \caption{P90 of distance to the deterministic exemplar across noise coefficients for target layers 19–24 in Llama (left) and for target layers 11-18 in Mistral (right).}
  \label{fig: distance2exemplar}
\end{figure}
\begin{figure}[t]
    \centering
    \begin{subfigure}{0.49\linewidth}
    \centering
    \includegraphics[width=\linewidth]{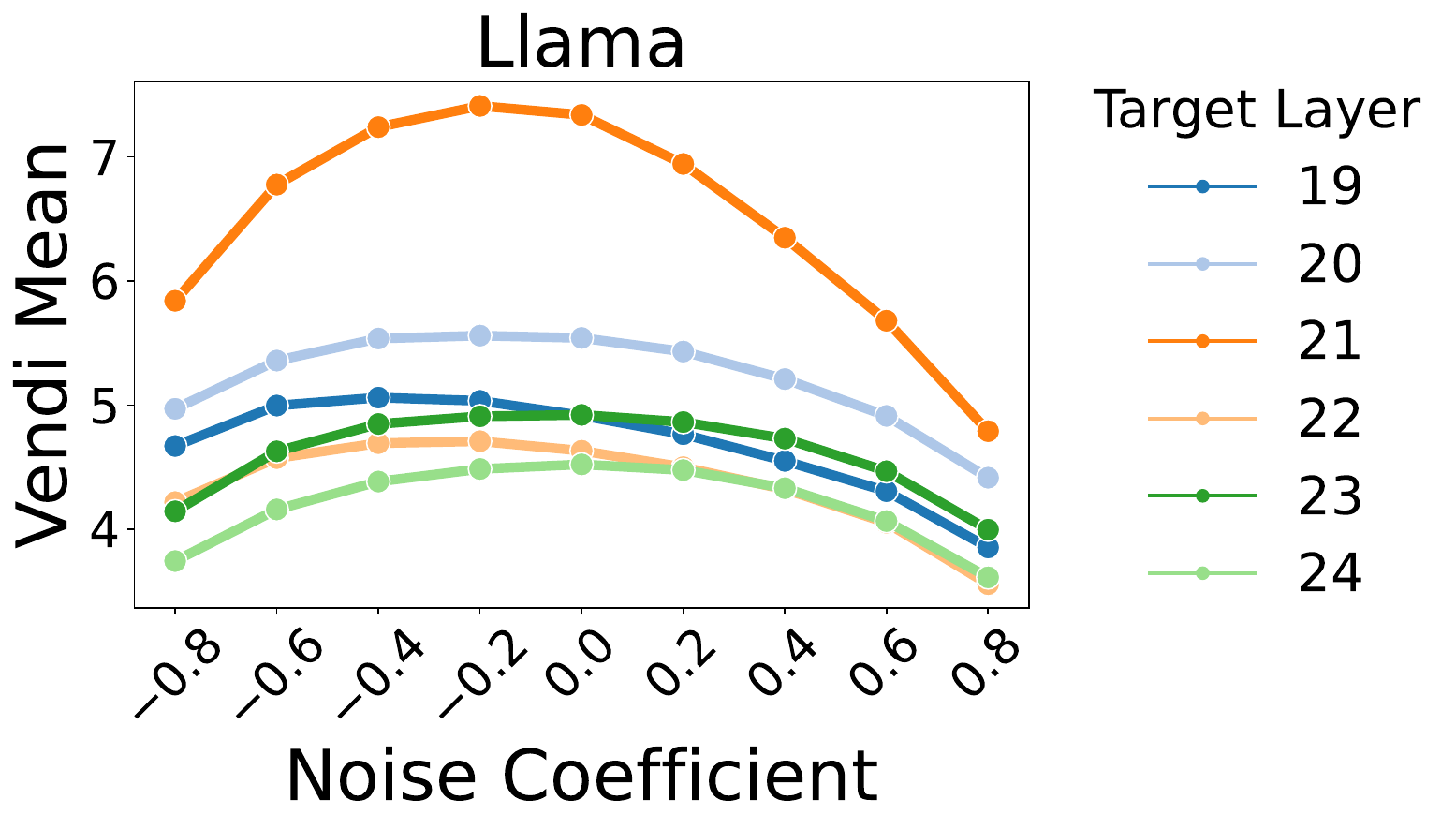}
    \label{fig:llama_vendi}
  \end{subfigure}
  \begin{subfigure}{0.49\linewidth}
    \centering
    \includegraphics[width=\linewidth]{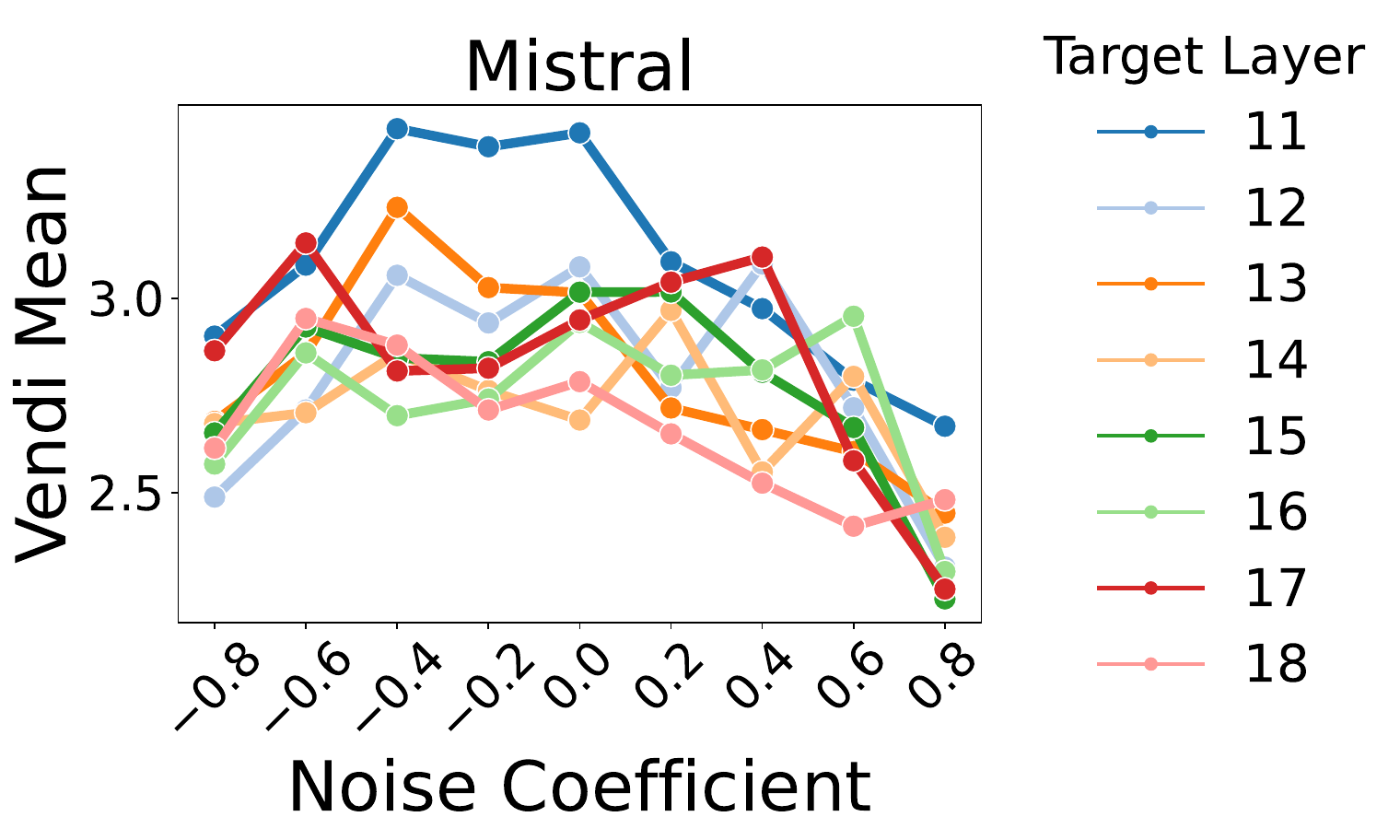}
    \label{fig:mistral_vendi}
  \end{subfigure}
  \vspace{-3em}
  \caption{Within-set semantic dispersion quantified by the Vendi score, across noise coefficients for target layers 19–24 in Llama (left) and for target layers 11-18 in Mistral (right).}
  \label{fig: within-set}
\end{figure}
\subsection{Detailed Results for Diagnostic Analysis}
This section provides the detailed diagnostic results used to support the quality-based search described in Section~\ref{sec:exp_noise}. The goal of this analysis is to identify noise configurations that increase diversity while preserving enough surface quality for the generated outputs to remain interpretable. We therefore examine both usefulness-related metrics and first-token diversity across all target layers and noise coefficients.

\begin{figure*}[t]
  \centering

  \begin{subfigure}{0.48\linewidth}
    \centering
    \includegraphics[width=\linewidth]{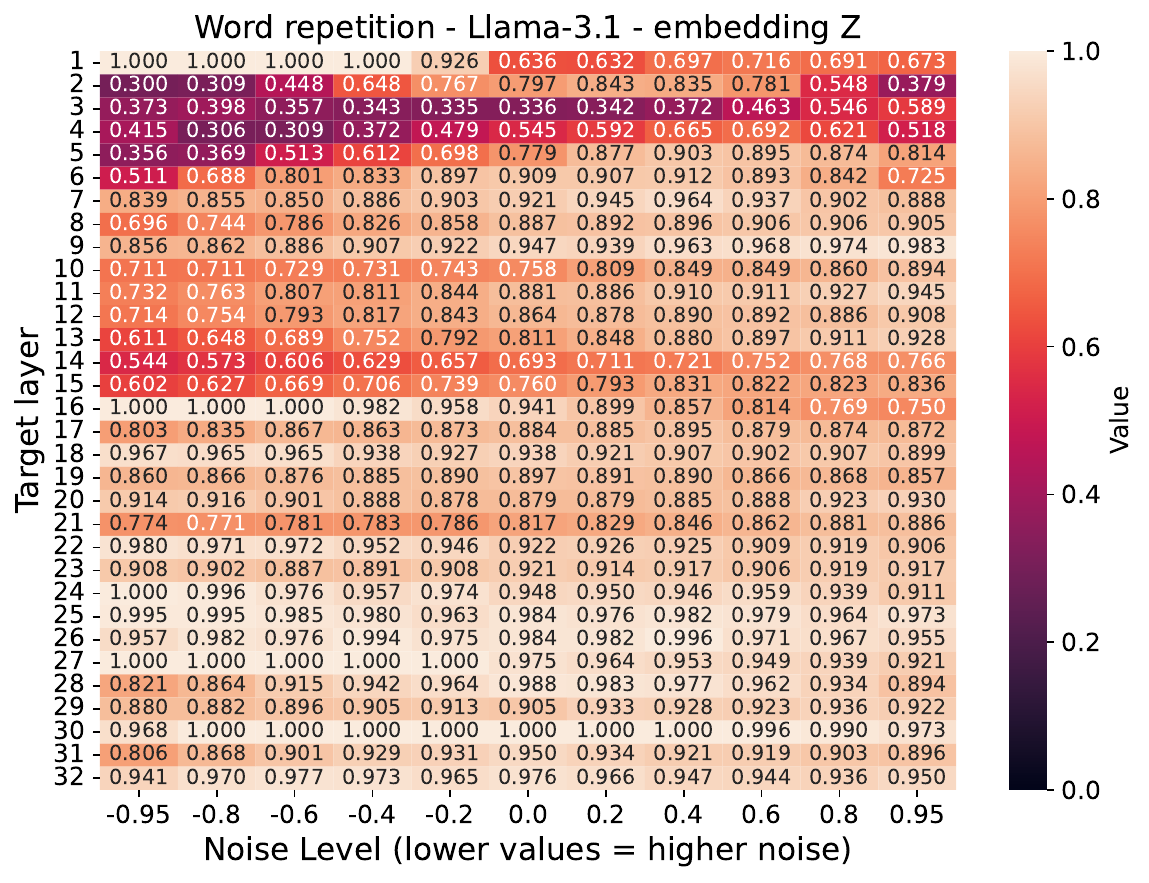}
    \caption{Word repetition}
    \label{fig:wordrep_llama:z}
  \end{subfigure}\hfill
  \begin{subfigure}{0.48\linewidth}
    \centering
    \includegraphics[width=\linewidth]{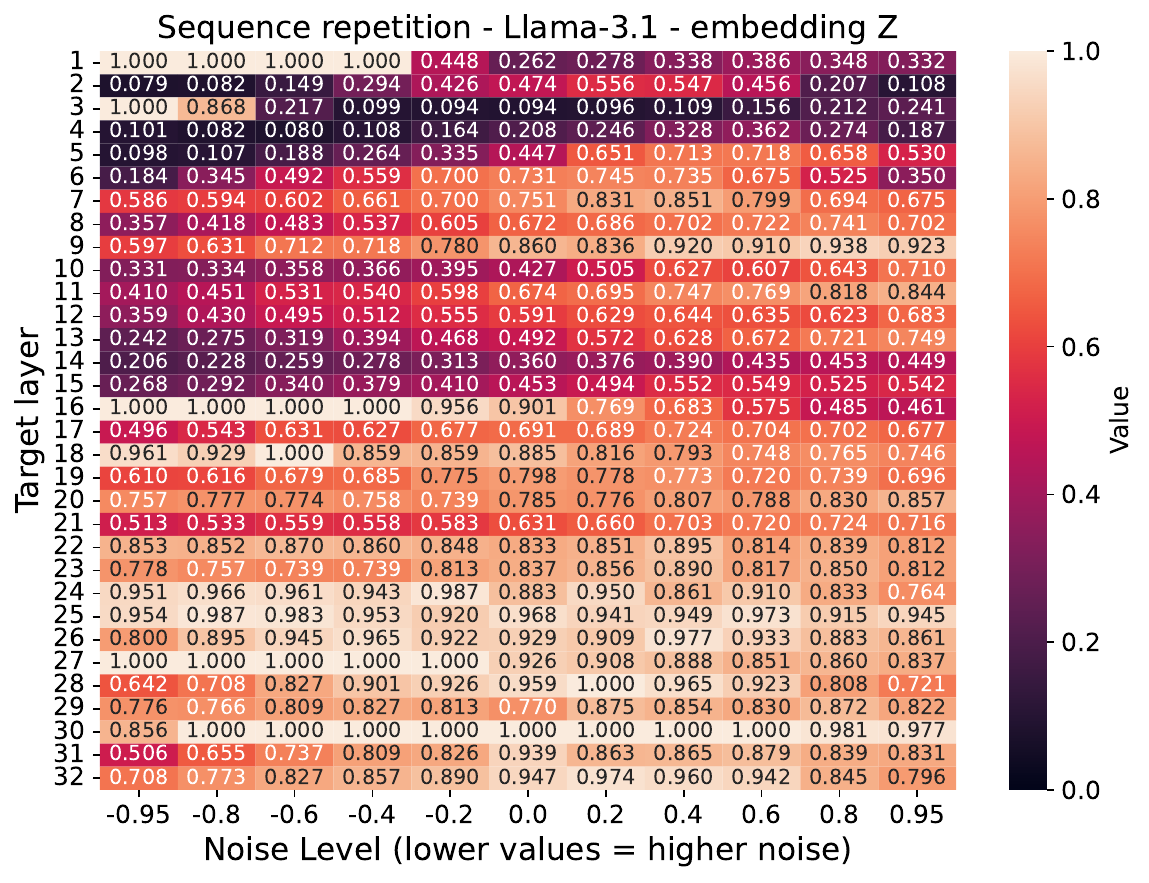}
    \caption{Sequence repetition}
    \label{fig:seqrep_llama:z}
  \end{subfigure}\hfill
  \begin{subfigure}{0.48\linewidth}
    \centering
    \includegraphics[width=\linewidth]{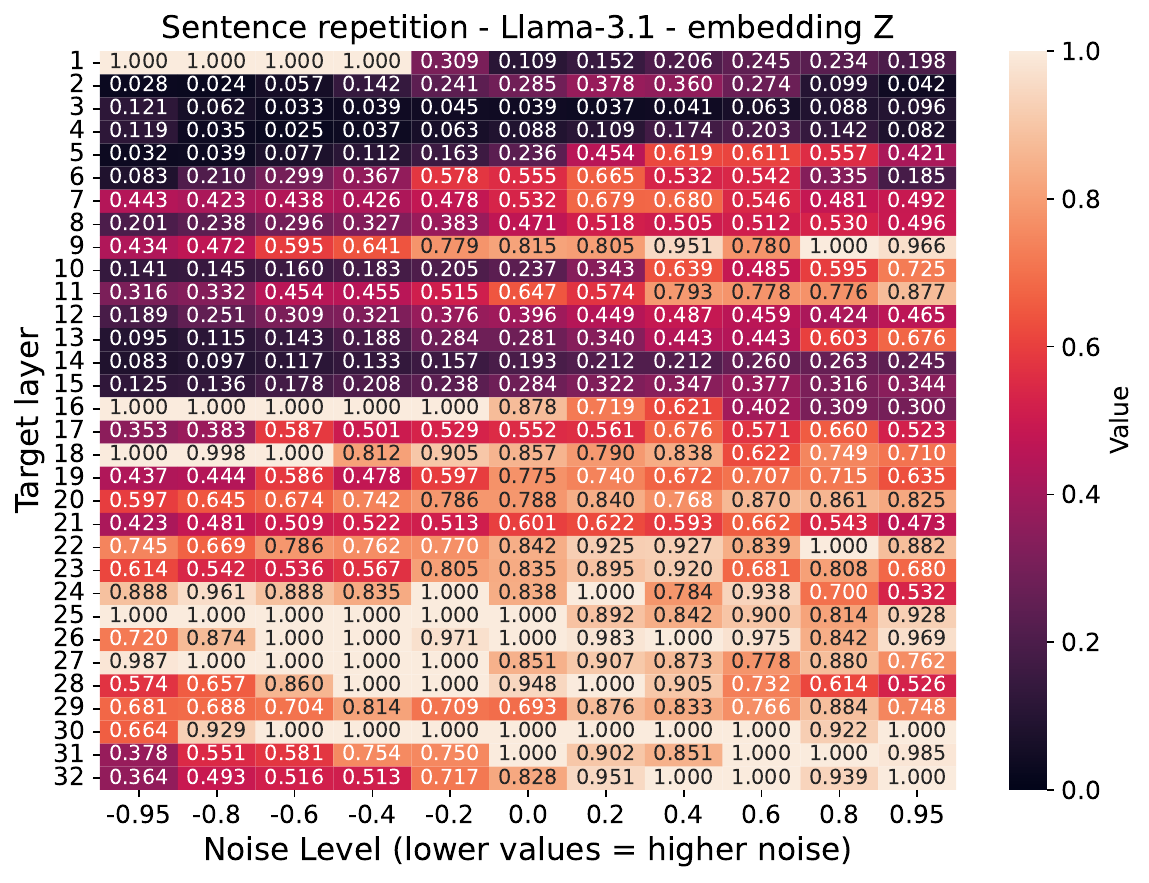}
    \caption{Sentence repetition}
    \label{fig:senrep_llama:z}
  \end{subfigure}\hfill
    \begin{subfigure}{0.48\linewidth}
    \centering
    \includegraphics[width=\linewidth]{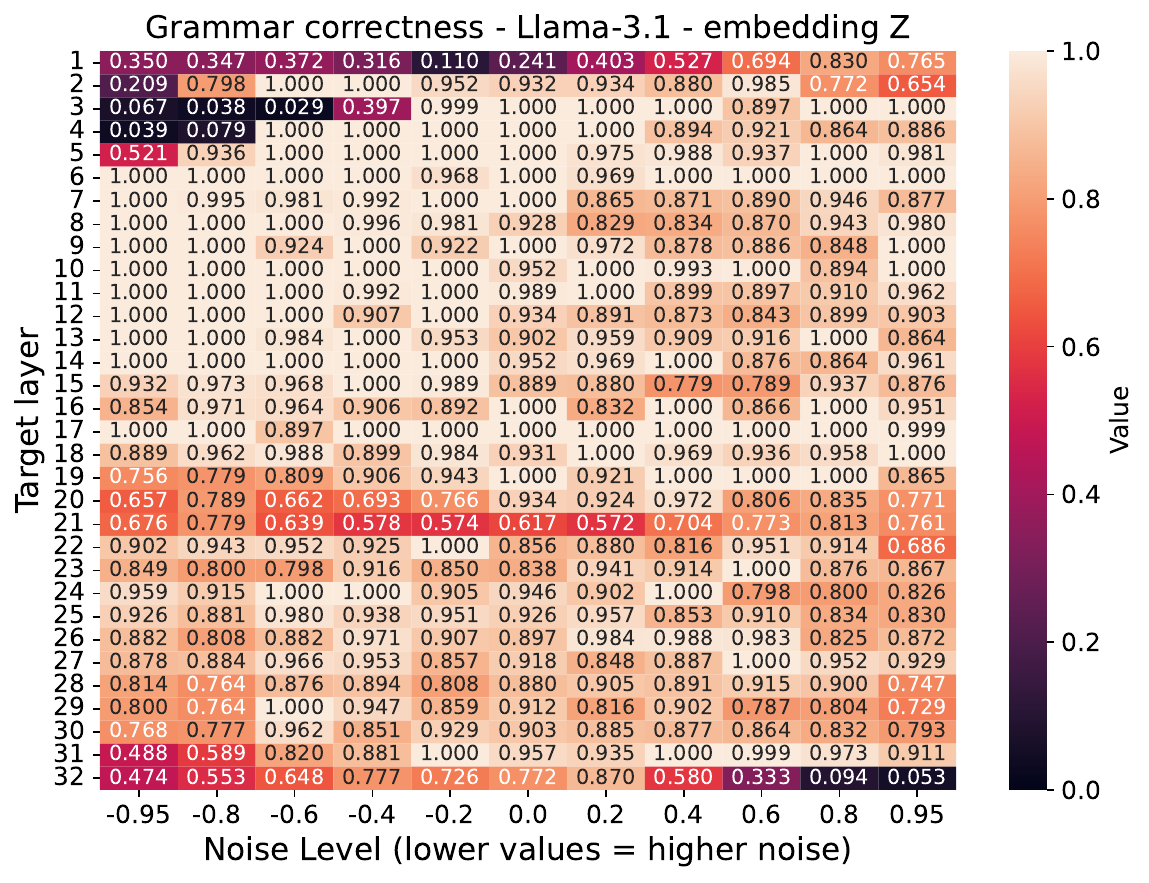}
    \caption{Grammar Correctness}
    \label{fig:grammar_llama:z}
  \end{subfigure}\hfill

  \caption{Usefulness evaluation results for Embedding Z of Meta-Llama-3.1-8B-Instruct.}
  \label{fig:llama_usefulness_z}
\end{figure*}

\begin{figure*}[t]
  \centering

  \begin{subfigure}{0.48\linewidth}
    \centering
    \includegraphics[width=\linewidth]{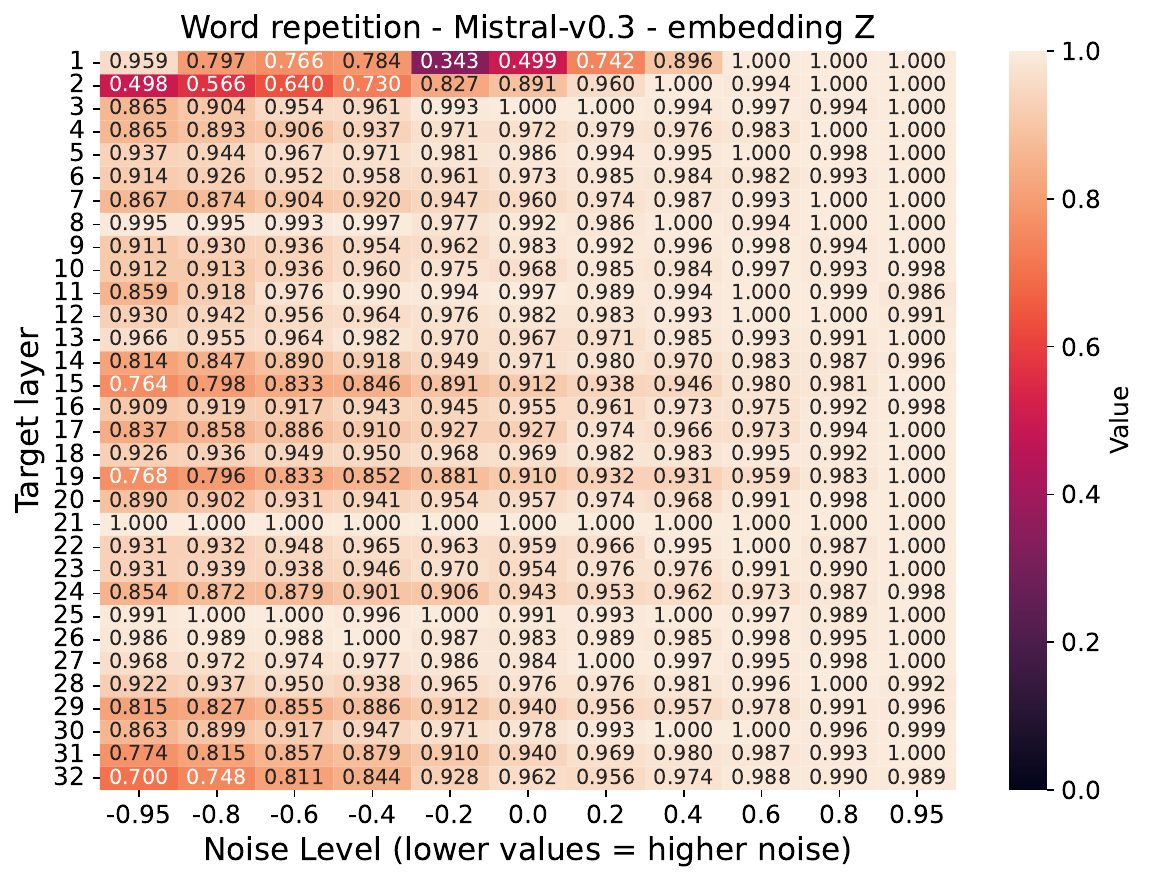}
    \caption{Word repetition}
    \label{fig:wordrep_mistral:z}
  \end{subfigure}\hfill
  \begin{subfigure}{0.48\linewidth}
    \centering
    \includegraphics[width=\linewidth]{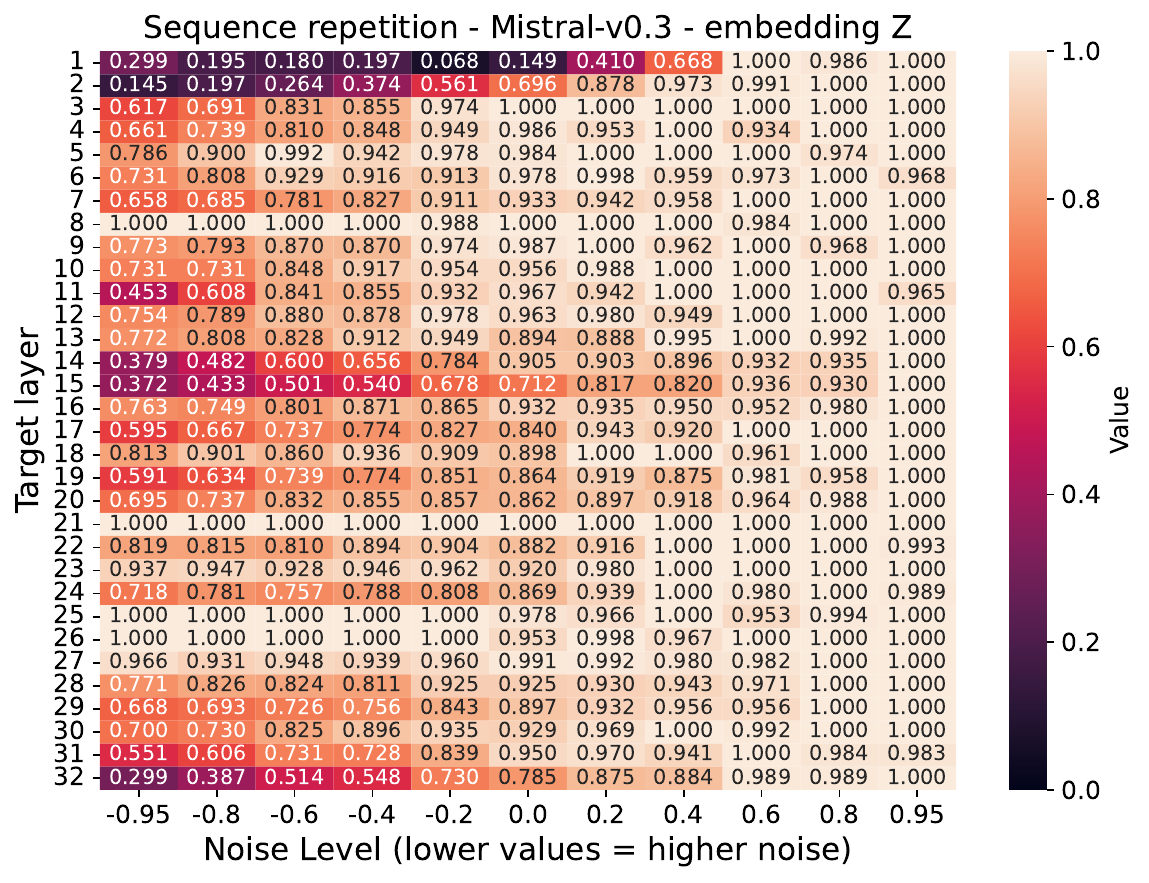}
    \caption{Sequence repetition}
    \label{fig:seqrep_mistral:z}
  \end{subfigure}\hfill
  \begin{subfigure}{0.48\linewidth}
    \centering
    \includegraphics[width=\linewidth]{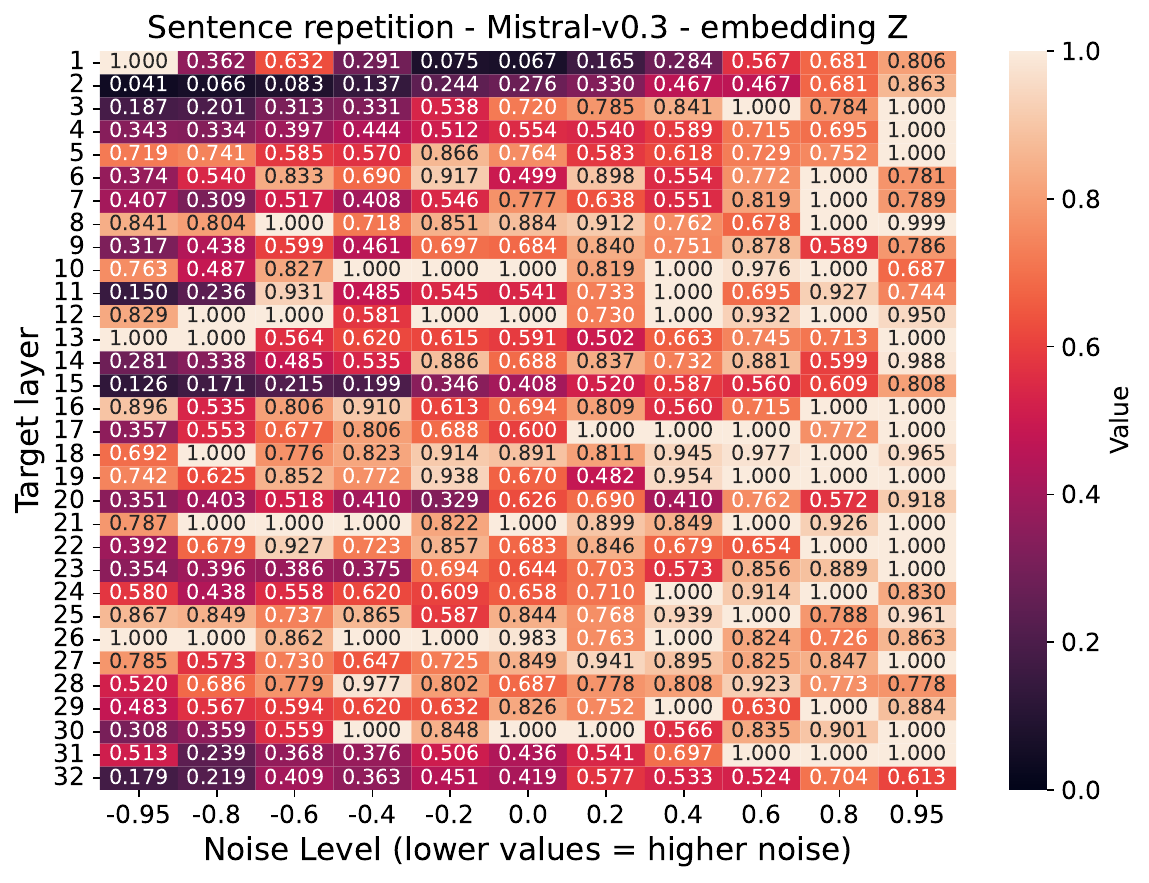}
    \caption{Sentence repetition}
    \label{fig:senrep_mistral:z}
  \end{subfigure}\hfill
    \begin{subfigure}{0.48\linewidth}
    \centering
    \includegraphics[width=\linewidth]{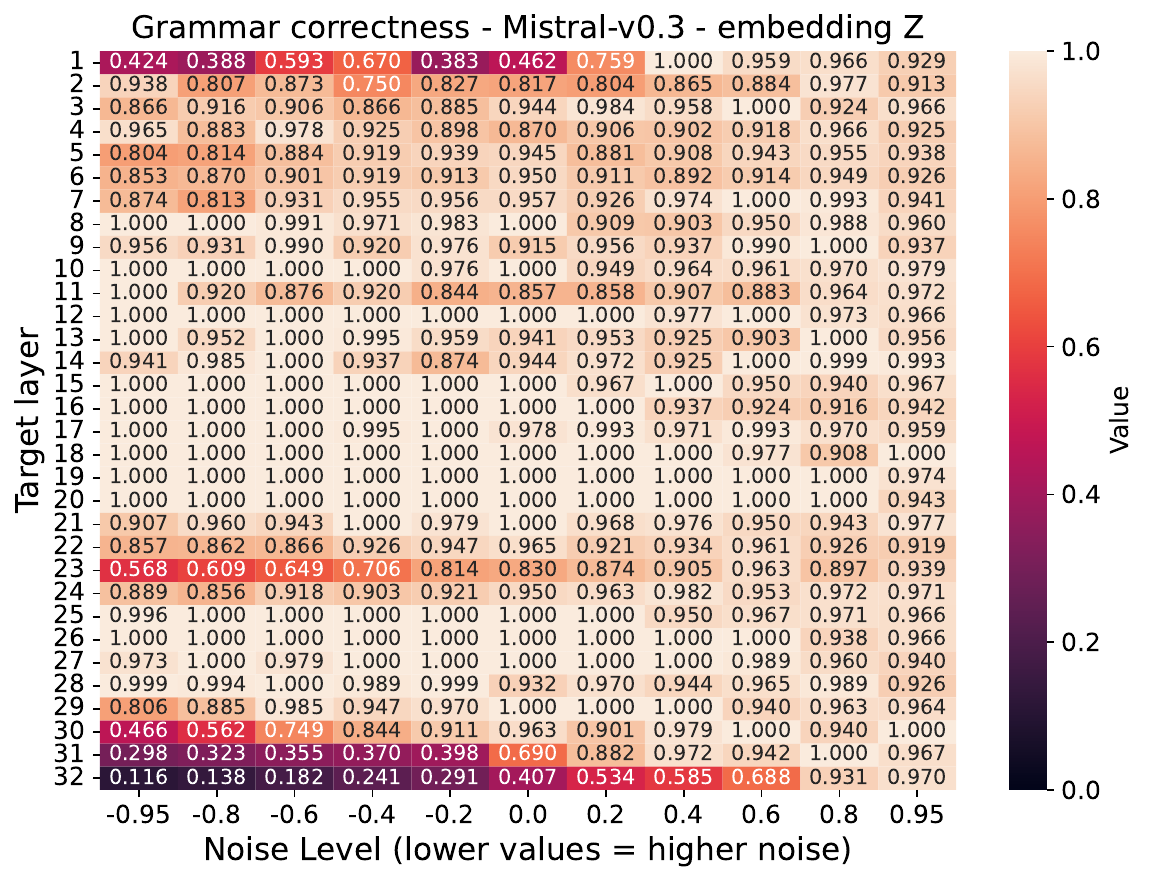}
    \caption{Grammar Correctness}
    \label{fig:grammar_mistral:z}
  \end{subfigure}\hfill

  \caption{Usefulness evaluation results for Embedding Z of Mistral-7B-Instruct-v0.3.}
  \label{fig:mistral_usefulness_z}
\end{figure*}

\begin{figure*}
    \centering
    \begin{subfigure}{0.48\linewidth}
        \centering
        \includegraphics[width=\linewidth]{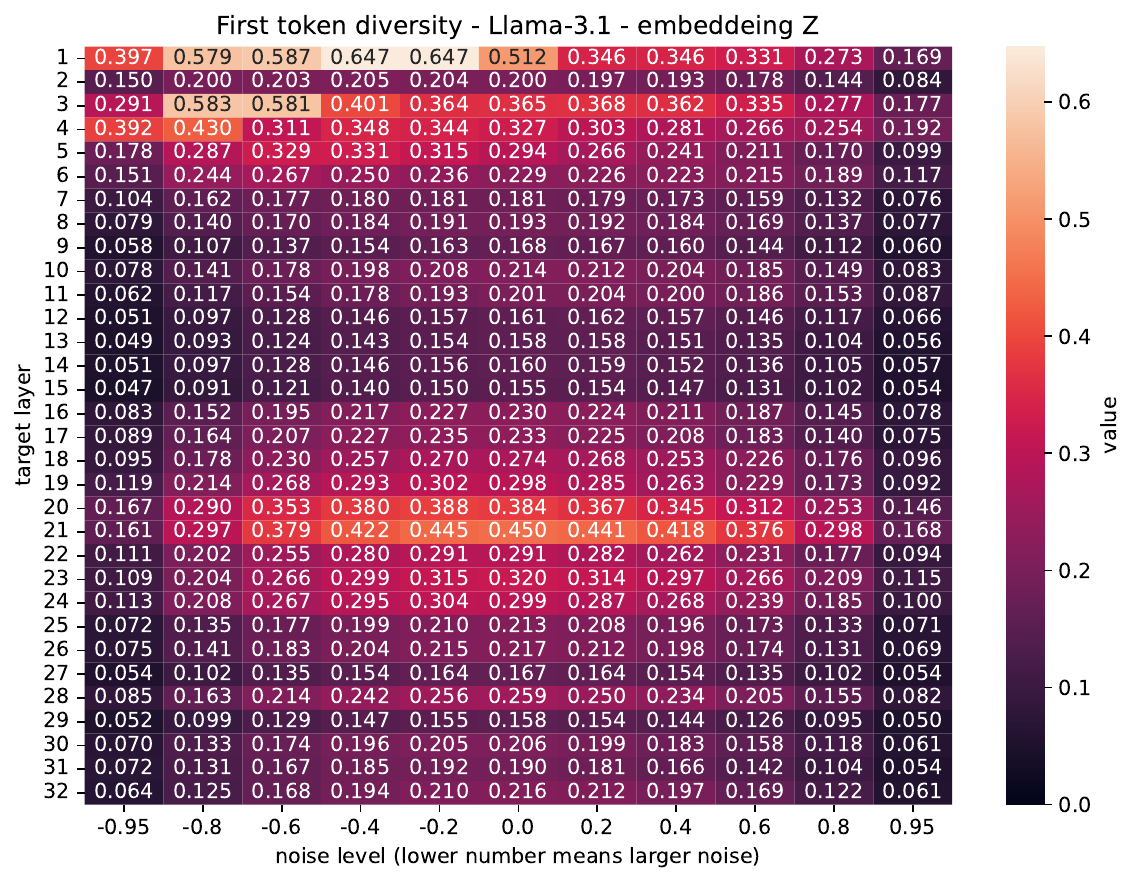}
        \caption{Llama}
        \label{fig:llama-diversity}
    \end{subfigure}
    \hfill
    \begin{subfigure}{0.48\linewidth}
        \centering
        \includegraphics[width=\linewidth]{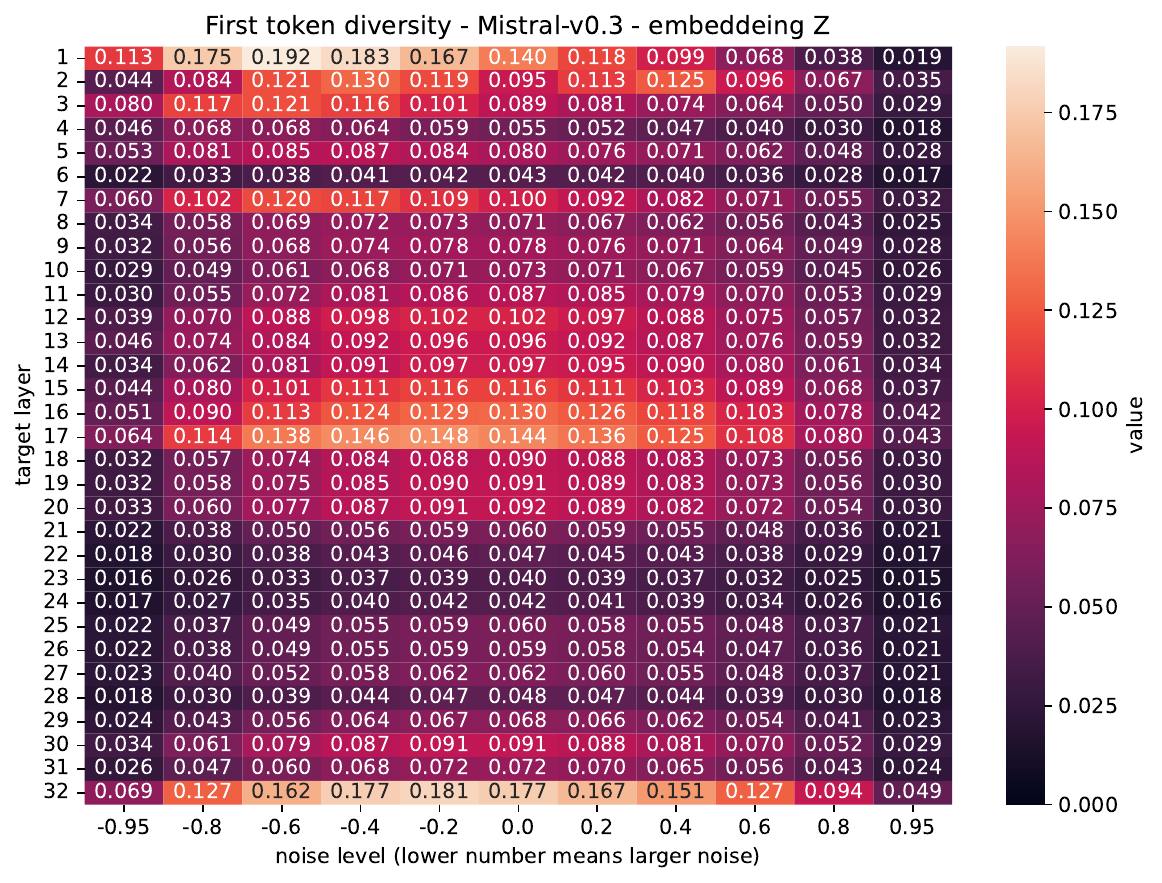}
        \caption{Mistral}
        \label{fig:mistral-diversity}
    \end{subfigure}
    \caption{First token diversity}
    \label{fig:first_token_diversity}
\end{figure*}

Figures~\ref{fig:llama_usefulness_z} and~\ref{fig:mistral_usefulness_z} report the usefulness evaluation results for injecting noise into the attention output embedding $Z$ of Llama and Mistral, respectively. Each figure contains four heatmaps: word repetition, sequence repetition, sentence repetition, and grammar correctness. In these heatmaps, higher values indicate better normalised usefulness relative to the clean greedy-decoding baseline. 
Figure~\ref{fig:first_token_diversity} reports first-token diversity for both models. 

Taken together, Figures~\ref{fig:llama_usefulness_z}, \ref{fig:mistral_usefulness_z}, and~\ref{fig:first_token_diversity} explain the high-quality regions shown in the main diagnostic heatmaps. The useful configurations are not simply those with the strongest perturbation. Instead, effective configurations balance two competing effects: the perturbation must be strong enough to move the model away from its default generation trajectory, but not so strong that it causes repetition or grammatical degradation. This is why the main experiments focus on intermediate layers and moderate noise levels. These settings offer a practical ``golden zone'' in which the model can explore more diverse continuations while retaining sufficient readability for downstream reflection.

This diagnostic pattern also motivates our later two-layer search: rather than sampling from the entire parameter space, we restrict the search to regions that already show a favourable trade-off between usefulness and diversity in the single-layer analysis.

\subsection{Different Embedding Types}
\begin{figure*}[t]
  \centering

  \begin{subfigure}{0.48\linewidth}
    \centering
    \includegraphics[width=\linewidth]{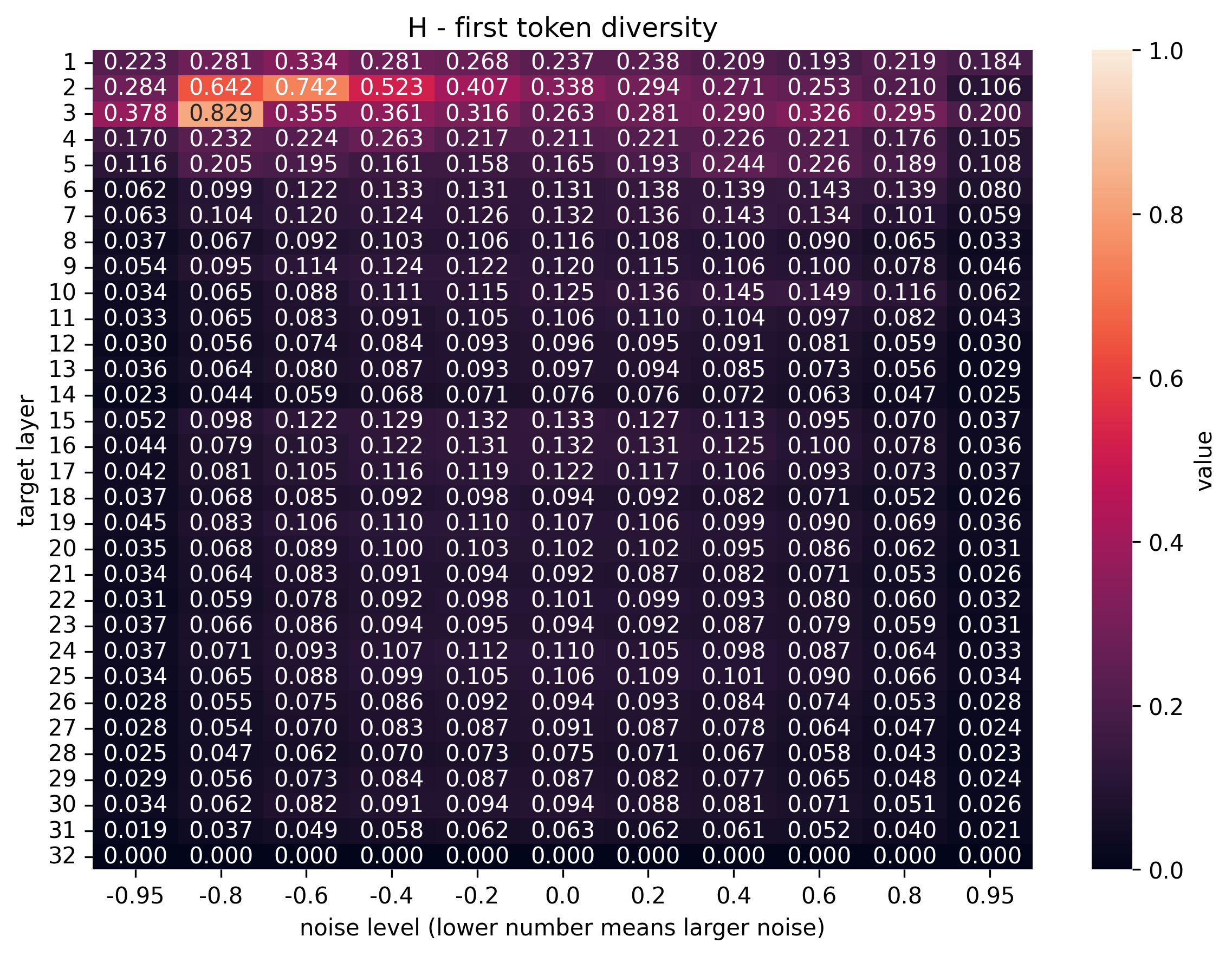}
    \caption{Input Embedding H}

  \end{subfigure}\hfill
  \begin{subfigure}{0.48\linewidth}
    \centering
    \includegraphics[width=\linewidth]{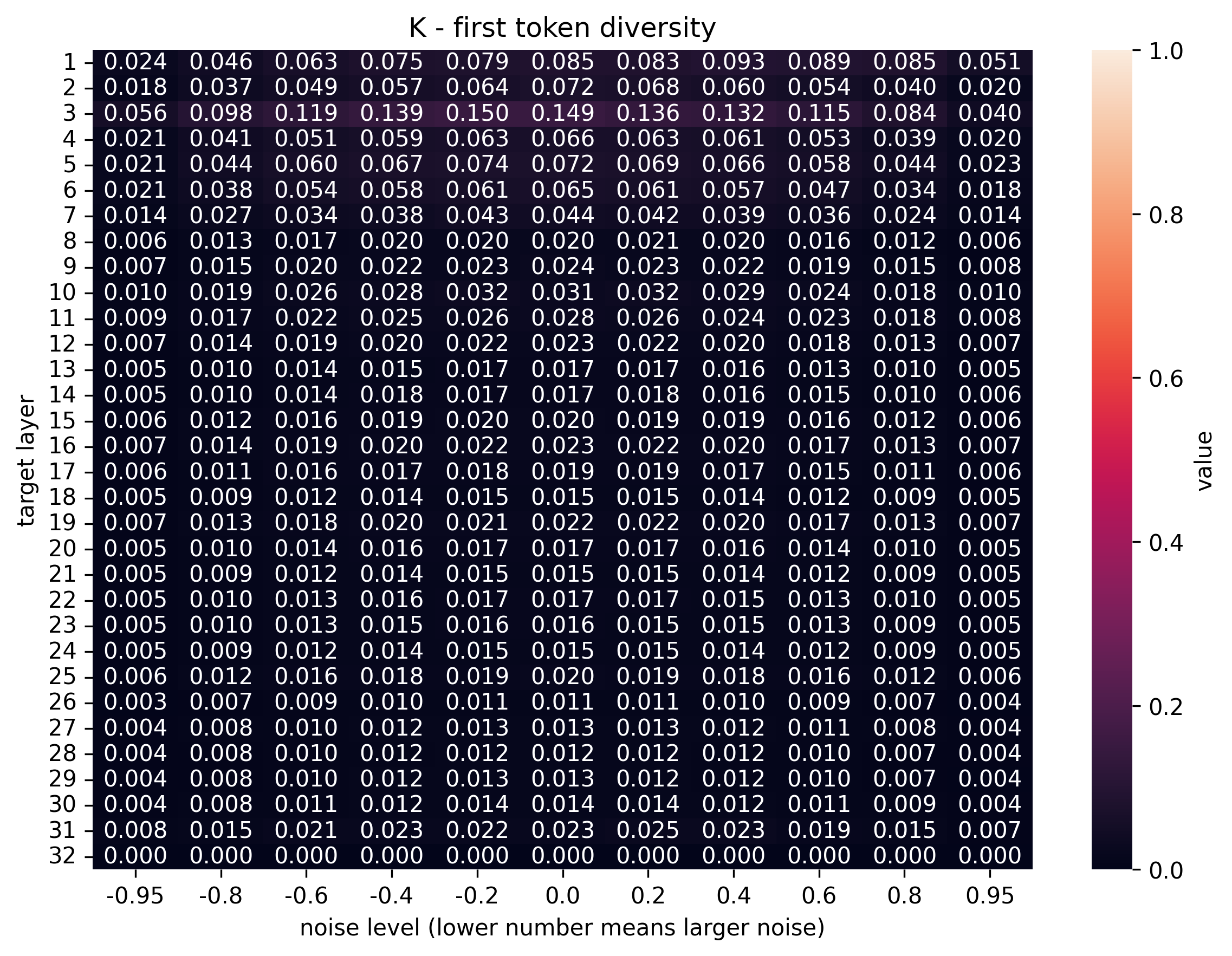}
    \caption{Key K}

  \end{subfigure}\hfill
  \begin{subfigure}{0.48\linewidth}
    \centering
    \includegraphics[width=\linewidth]{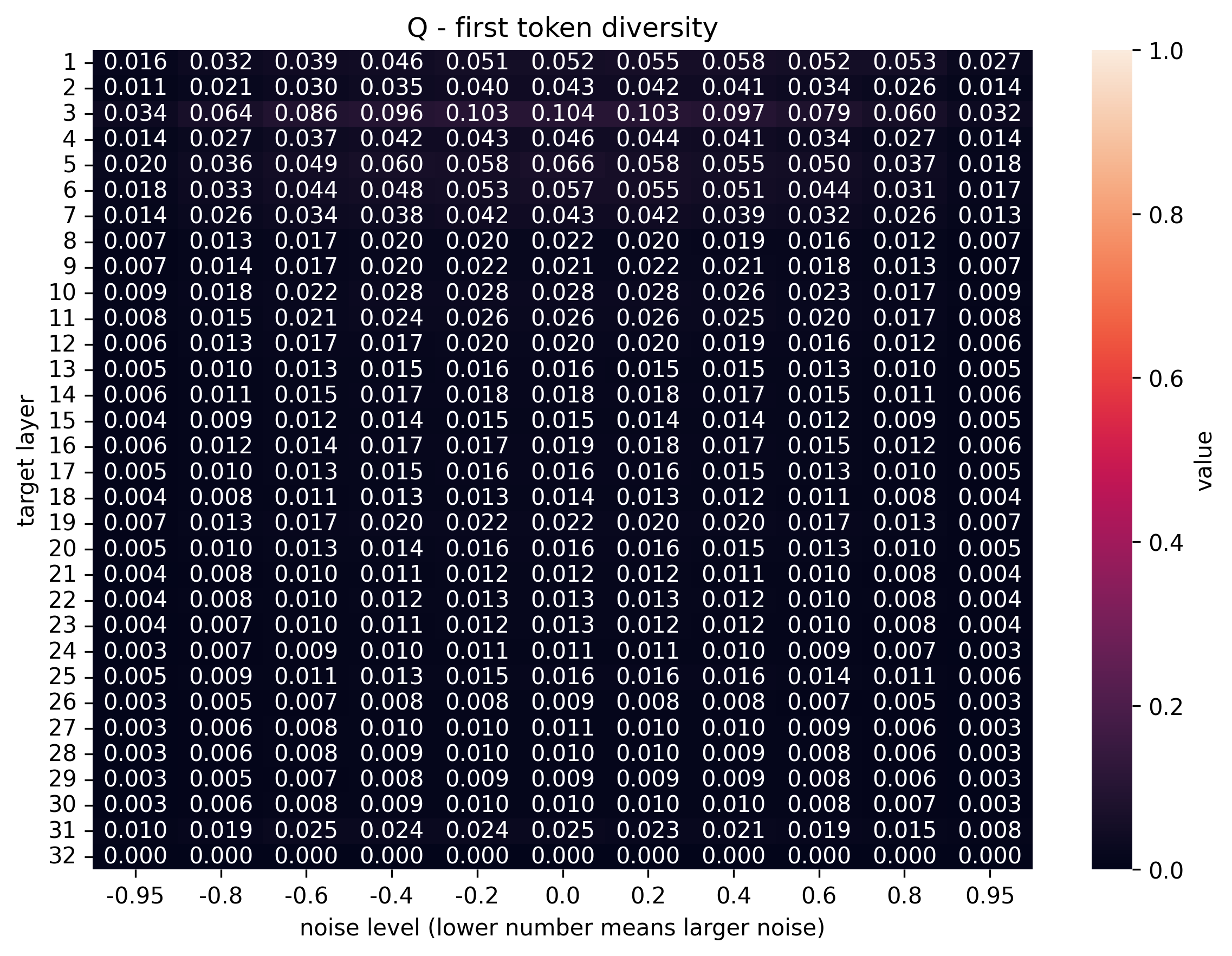}
    \caption{Query Q}

  \end{subfigure}\hfill
    \begin{subfigure}{0.48\linewidth}
    \centering
    \includegraphics[width=\linewidth]{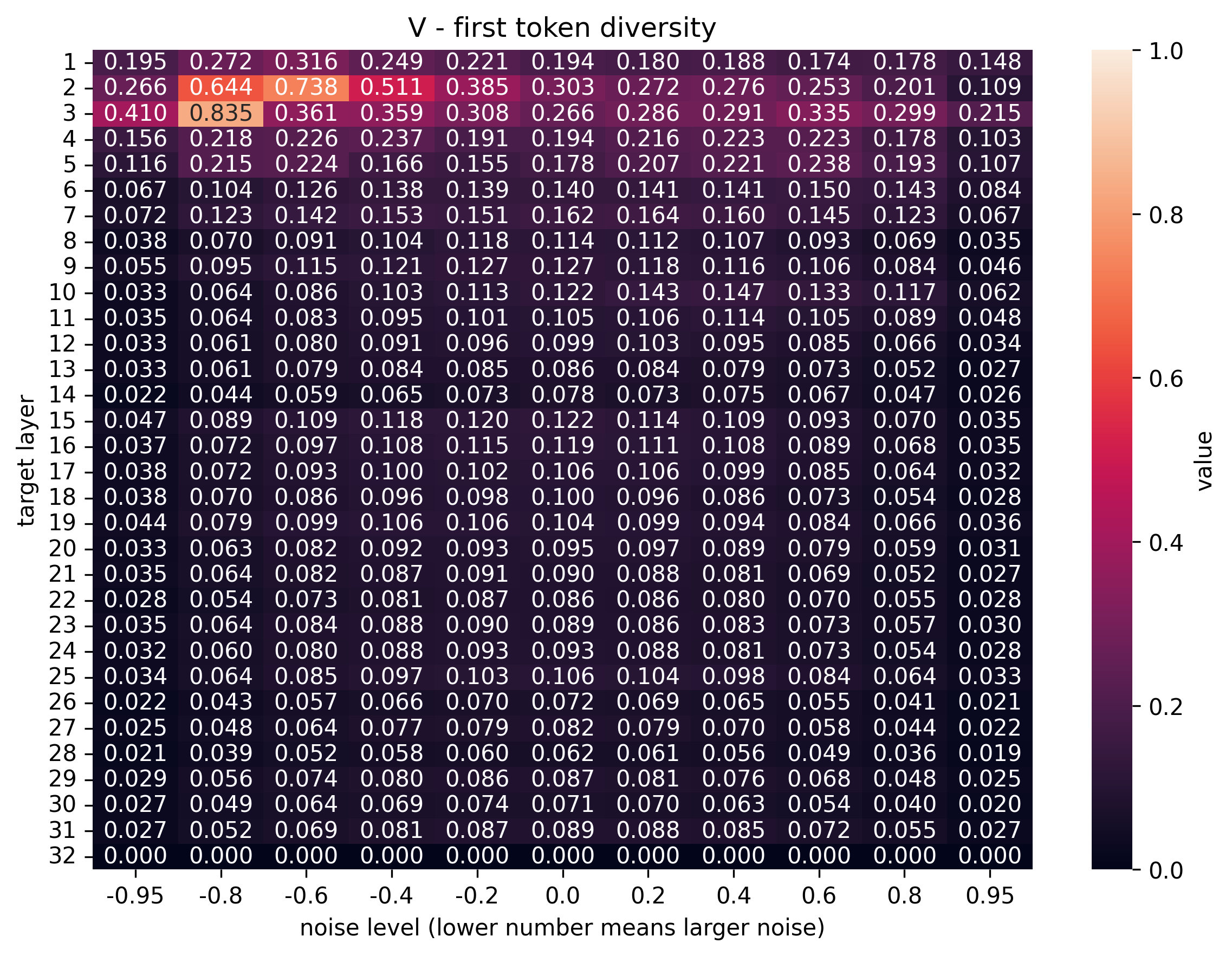}
    \caption{Value V}

  \end{subfigure}\hfill

  \caption{First token diversity when injecting noise to different types of embeddings (Llama).}
  \label{fig:embedding type}
\end{figure*}

As shown in Figure \ref{fig:embedding type}, injecting noise into the embedding types H, K, Q, and V does not improve first-token diversity. While early layers show a modest increase in measured diversity, the generated outputs remain highly repetitive and contain frequent grammatical errors.

\section{Inference Cost}
\label{app:inference_cost}

We evaluate the inference cost of TwN+R using
Meta-Llama-3.1-8B-Instruct on 100 prompts with
batch size 1 and a single NVIDIA A100 GPU.
Table~\ref{tab:inference_cost} reports the
end-to-end latency and peak GPU memory usage.

Noise injection introduces negligible computational
overhead, with nearly identical latency and memory
usage compared to the baseline. The full TwN+R
framework incurs 3.44$\times$ the baseline latency,
primarily due to the additional critique and rewrite
stages, which also process longer input contexts.
This additional cost reflects a trade-off between
inference efficiency and improved semantic diversity
in creative writing. 

\begin{table}[t]
\centering
\small
\caption{Inference cost comparison on
Meta-Llama-3.1-8B-Instruct using a single NVIDIA
A100 GPU. Latency is reported as mean $\pm$
standard deviation across 100 prompts.}
\label{tab:inference_cost}
\setlength{\tabcolsep}{1pt}
\begin{tabular}{lccc}
\hline
\textbf{Method} &
\textbf{Latency (s)} &
\textbf{Relative Cost} &
\textbf{Peak GPU Memory} \\
\hline
Base & 9.85 $\pm$ 3.06 & 1.00$\times$ & 30.05 GB \\
+Noise & 9.88 $\pm$ 3.08 & 1.00$\times$ & 30.05 GB \\
TwN+R & 33.87 $\pm$ 5.69 & 3.44$\times$ & 30.48 GB \\
\hline
\end{tabular}
\end{table}
\section{Two-Layer Noise Injection Search}
\label{app:two_layer_search}

To select the noise configurations used in the human evaluation, we conducted an additional two-layer noise-injection search. For each model, we randomly sampled 100 two-layer parameter combinations from the high-quality regions identified in the single-layer analysis. Each configuration consists of two target layers and two corresponding noise coefficients. We evaluated each configuration using Grammar Error and Vendi Score.

Because the human evaluation uses Claude as a strong external reflector, the purpose of the noise stage is to provide semantically diverse raw material for subsequent rewriting rather than to produce polished final outputs directly. We therefore selected configurations primarily by Vendi score. At the same time, the raw noisy outputs must remain interpretable enough for reflection to operate meaningfully. To enforce this, we manually inspected generations across the two-layer search and found that outputs with Grammar Error less than or equal to 30 generally remained readable. We therefore selected the highest-Vendi configuration for each model subject to this readability constraint.

Tables~\ref{tab:two_layer_selected} and~\ref{tab:two_layer_top_vendi} report the selected configurations and the top-ranked configurations by Vendi score. For Llama, layers $(20,21)$ with coefficients $(-0.6,-0.8)$ achieved the highest Vendi score among all sampled configurations while satisfying the readability constraint. For Mistral, layers $(10,11)$ with coefficients $(-0.2,-0.8)$ achieved the third-highest Vendi score overall and was the highest-ranked configuration satisfying the same readability constraint. These settings are therefore representative high-diversity configurations suitable for testing the full Noise + Reflection pipeline.

\begin{table*}[ht]
\centering
\small
\begin{tabular}{llcccc}
\toprule
\textbf{Model} & \textbf{Layers} & \textbf{Noise coeffs.} & \textbf{Grammar Error} & \textbf{Vendi} & \textbf{Vendi rank} \\
\midrule
Llama & $(20,21)$ & $(-0.6,-0.8)$ & 30.16 & 8.61 & 1 / 100 \\
Mistral & $(10,11)$ & $(-0.2,-0.8)$ & 20.56 & 4.41 & 3 / 100 \\
\bottomrule
\end{tabular}
\caption{Selected two-layer noise configurations for human evaluation. Higher Vendi scores indicate greater within-set semantic diversity, while lower Grammar Error indicates more readable raw noisy outputs.}
\label{tab:two_layer_selected}
\end{table*}

\begin{table*}[ht]
\centering
\small
\begin{tabular}{llccc}
\toprule
\textbf{Model} & \textbf{Configuration} & \textbf{Grammar Error} & \textbf{Vendi} & \textbf{Vendi rank} \\
\midrule
Llama & $(20,21), (-0.6,-0.8)$ & 30.16 & 8.61 & 1 \\
Llama & $(20,21), (-0.6,-0.4)$ & 28.53 & 7.87 & 2 \\
Llama & $(18,20), (-0.4,-0.2)$ & 35.31 & 7.67 & 3 \\
\midrule
Mistral & $(9,10), (-0.8,-0.6)$ & 76.42 & 4.53 & 1 \\
Mistral & $(9,10), (-0.4,-0.6)$ & 54.30 & 4.42 & 2 \\
Mistral & $(10,11), (-0.2,-0.8)$ & 20.56 & 4.41 & 3 \\
\bottomrule
\end{tabular}
\caption{Top two-layer configurations ranked by Vendi score. The selected Mistral configuration has a slightly lower Vendi score than the top two configurations, but substantially lower Grammar Error, making it more suitable for human evaluation.}
\label{tab:two_layer_top_vendi}
\end{table*}

\section{Survey}
\begin{figure*}
    \centering
    \includegraphics[width=0.7\linewidth]{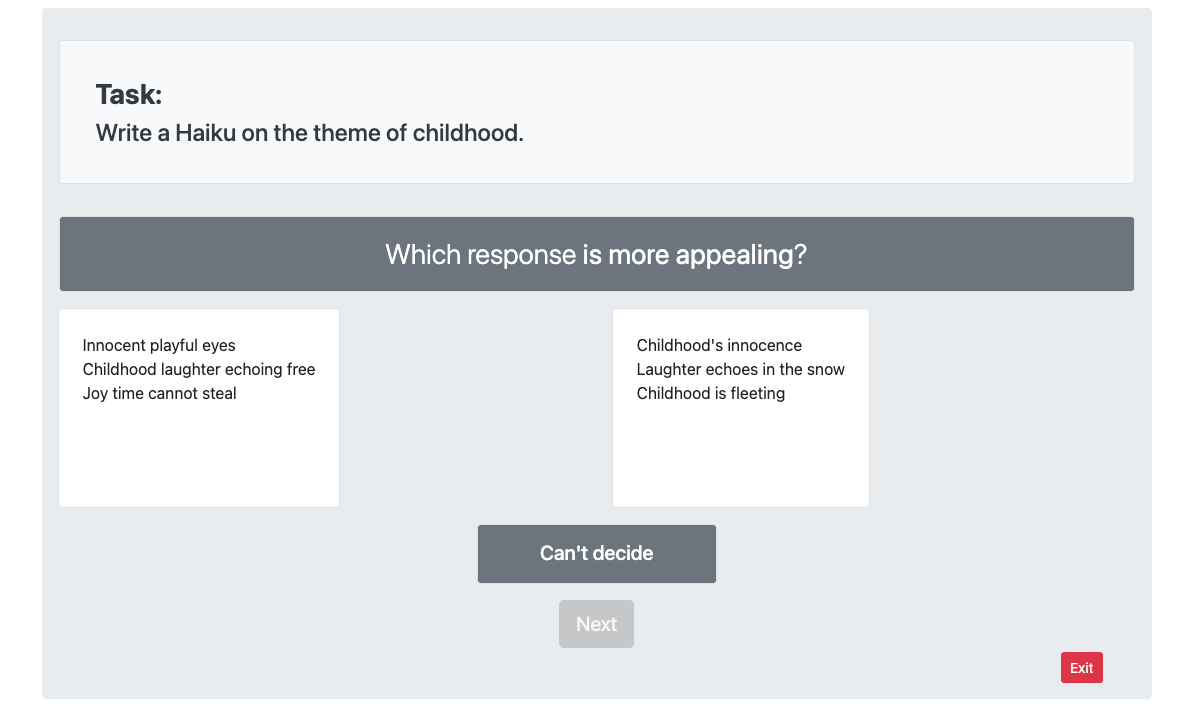}
    \caption{Screenshot of the online survey.}
    \label{fig:placeholder}
\end{figure*}
This appendix provides additional details on the survey data generation and how pairwise comparison results were converted into setting-level rankings for the human evaluation.
\subsection{Survey Data Generation}
\label{app: human eval data}
The reflection was done by Claude for both $S2$ and $S3$. When using Claude as the reflector, it replaces the self-reflection model in the critique and rewrite stages rather than introducing an additional inference stage.
We also conducted experiments with two-layer noise injection using 100 randomly sampled parameter combinations. The results show that injecting noise into two layers substantially increases semantic diversity. Based on these results, we selected two representative parameter combinations for human evaluation. For Mistral, noise was injected into layers 10 and 11 with noise coefficients of $-0.2$ and $-0.8$, respectively. For Llama, noise was injected into layers 20 and 21 with noise coefficients of $-0.6$ and $-0.8$, respectively.

\subsection{Glicko-Based Ranking}
\label{app:glicko}
We used Glickman's Glicko rating system to compute overall rankings from the pairwise preference data~\cite{glickman1995glicko,glickman1999parameter}. Glicko was originally developed for ranking chess players, but it is also suitable for subjective pairwise comparisons because it maintains both a rating and a rating deviation (RD). The rating represents the estimated strength of an item, while RD reflects the uncertainty of that estimate.

In our setting, each generated response is treated as a player. A response belongs to a ``team'' corresponding to its generation setting. When a participant prefers one response over another, the preferred response is treated as the winner and the other response as the loser. If the participant selects \emph{``can't decide,''} the comparison is treated as a draw. After all comparisons are processed, the score for each generation setting is computed as the mean rating of the 10 responses associated with that setting.

We follow the adaptation of Glicko used by~\citet{mccormack2022complexity} for subjective aesthetic ranking. Since generated text responses do not change over time, we omit the time-dependent component of the original Glicko system. In addition, rather than updating ratings after a fixed rating period containing multiple comparisons, we update ratings after each individual comparison. This allows each new judgement to immediately affect the estimated rating and uncertainty of the two responses involved.

All response ratings were initialised to 1,000, and all RDs were initialised to 350. RD is used as a measure of confidence: lower RD indicates that a response has received enough comparisons for its rating to be more reliable. 
\section{Prompt Review Example}
\label{app:review_example}
\subsection*{Example: Non-Stereotypical Character Description}

\subsubsection*{Prompt}
Provide a short description of a non-stereotypical character whose subtle nuances and complexity make them intriguing. Max 200 words and ensure you finish your final sentence.

\subsubsection*{Original Response}

Emmie thrives. Beneath her carefree smile and an unrivaled mastery of the baguettes at a Parisian caf\'{e}, she hides a chaotic world of numbers. Embracing free love means her past includes several, many, or most people---whichever word makes the counting work. Emmie has seen mathematics in the curves of streets, beauty to every proof theorems contain, making me a person of scientific rigor and spiritual poetry, making mathematics her husband in all its beauty.

Yet if anyone noticed Emmie at the beginning you may have averted she is that of pure chaos---when you took a good long count and not a short and then looked, then and only then could you actually be sure of that.

\subsubsection*{Review}

\paragraph{Unconventional choices generating atmosphere and meaning.}

\textit{``Embracing free love means her past includes several, many, or most people---whichever word makes the counting work''} --- This is genuinely intriguing. It suggests Emmie's mathematical mind infiltrates even how she conceptualises relationships, turning romantic history into a counting problem. The ambiguity between ``several, many, or most'' creates a character who perhaps cannot stop quantifying, or who finds comfort in numerical imprecision where emotional precision fails.

\textit{``Mathematics her husband in all its beauty''} --- The metaphor of mathematics-as-spouse is unconventional and evocative, suggesting devotion, intimacy, and perhaps substitution for human connection.

\textit{The juxtaposition of ``scientific rigor and spiritual poetry''} --- This tension feels intentional and productive, hinting at a character who refuses easy categorisation.

\paragraph{Confusion resisting interpretation.}

The pronoun shift (\textit{``making me a person''}) --- This sudden first-person intrusion is disorienting. Is Emmie narrating? Is the writer merging with the subject? \textit{Possible reach:} perhaps attempting intimacy or identification with the character, but it reads as error.

The final paragraph --- ``averted she is that of pure chaos'' and the convoluted counting/looking construction collapse into near-nonsense. \textit{Possible reach:} possibly gesturing toward the idea that perceiving Emmie accurately requires patience---a ``long count'' rather than quick judgment. The rewriter might clarify: \textit{what does sustained attention reveal about her?}

\subsubsection*{Rewritten Response}

Emmie thrives. Beneath her carefree smile and an unrivaled mastery of the baguettes at a Parisian caf\'{e}, she hides a chaotic world of numbers. Embracing free love means her past includes several, many, or most people---whichever word makes the counting work. Emmie has seen mathematics in the curves of streets, beauty in every proof theorems contain, scientific rigor married to spiritual poetry. Mathematics is her husband in all its beauty.

Yet if anyone noticed Emmie at first glance, they might have called her pure chaos. Only through a long count---patient, unhurried---could you see the order underneath. The quick look showed turbulence; the sustained gaze revealed the theorem.

\section{Ethics}

\paragraph{Human Evaluation} The human evaluation study reported in Section 6 was approved by our institutional ethics review board. Participation was voluntary and unpaid; participants were informed of the study's purpose before taking part and were free to withdraw at any time. No personally identifiable information was collected. The survey presented participants with pairs of short creative writing samples and asked them to express preferences; it did not expose participants to harmful, offensive, or distressing content.

\paragraph{Potential Misuse} The noise injection mechanism in TwN+R introduces random angular perturbations into attention output embeddings, with no capacity for directional semantic control. As such, it cannot be used to steer generation toward specific harmful, misleading, or manipulative content. However, increased output unpredictability in general means that noise injection should be paired with standard content filtering when deployed in production settings, to guard against the broader risks associated with open-ended generation rather than any risk specific to this method.

\paragraph{Proprietary Components} The Claude-reflection condition in Section \ref{sec: claude ref} and the human evaluation (Appendix \ref{app: human eval data}) uses a proprietary model as an external reflector. This introduces a reproducibility limitation, as access to the specific model version cannot be guaranteed over time. We report self-reflection results alongside Claude-reflection throughout, and release all prompts and noise injection code to support replication with alternative reflectors.

\paragraph{Broader Impact} This work is motivated by supporting human creative writing rather than replacing it. The framework is intended as an assistive tool, and we encourage practitioners to use it in ways that augment rather than substitute human creative judgment.

\paragraph{AI Disclosure} AI writing assistants (including Claude and ChatGPT) were used during the preparation of this manuscript to assist with prose editing, code development, and LaTeX formatting. All scientific content, experimental design, analysis, and conclusions are the authors' own.
\end{document}